\documentclass{article}

\usepackage{PRIMEarxiv}
\usepackage{markdown}
\usepackage[utf8]{inputenc} 
\usepackage[T1]{fontenc}    
\usepackage{hyperref}       
\usepackage{url}            
\usepackage{booktabs}       
\usepackage{amsfonts}       
\usepackage{nicefrac}       
\usepackage{microtype}      
\usepackage{lipsum}
\usepackage{graphicx}
\graphicspath{{media/}}     
\usepackage{amsmath,amssymb,amsfonts}
\usepackage{algorithmic}
\usepackage{graphicx}
\usepackage{textcomp}
\usepackage{xcolor}
\def\BibTeX{{\rm B\kern-.05em{\sc i\kern-.025em b}\kern-.08em
    T\kern-.1667em\lower.7ex\hbox{E}\kern-.125emX}}

\usepackage{amsmath,amssymb,amsfonts}
\usepackage{booktabs}
\usepackage{xspace}
\usepackage{multirow}
\usepackage{balance}
\usepackage{paralist}
\usepackage{microtype}
\usepackage{listings}
\usepackage{hyperref} 

\usepackage{xcolor}
\usepackage{subcaption}

\AtBeginDocument{%
  \providecommand\BibTeX{{%
    \normalfont B\kern-0.5em{\scshape i\kern-0.25em b}\kern-0.8em\TeX}}}

\lstdefinestyle{javastyle}{
    backgroundcolor=\color{white},   
    commentstyle=\color{teal},
    keywordstyle=\color{purple},
    numberstyle=\tiny\color{gray},
    basicstyle=\ttfamily\scriptsize,
    breakatwhitespace=false,         
    breaklines=true,                 
    captionpos=b,                    
    keepspaces=true,                 
    numbers=left,                    
    numbersep=5pt,                  
    showspaces=false,                
    showstringspaces=false,
    showtabs=false,                  
    tabsize=1
}
\usepackage{float}
\usepackage[ruled, vlined, linesnumbered]{algorithm2e}
\SetAlFnt{\small}
\SetAlCapNameFnt{\small}
\SetAlCapFnt{\small}
\SetFuncSty{textsc}
\AtBeginEnvironment{algorithm}{
	\DontPrintSemicolon
}

\newsavebox\CBox

\RequirePackage{float}
\RequirePackage[skins]{tcolorbox}
\newtcolorbox{custombox}[1]{
	colback=gray!10,
	colframe=gray!70,
	left=1mm,
	right=1mm,
	top=1mm,
	bottom=1mm,
	fonttitle=\bfseries,
	arc=0mm,
	leftrule=1mm,
	rightrule=0mm,
	toprule=0mm,
	bottomrule=0mm,
	notitle,
	before=\par\smallskip\noindent,
	before upper={\textbf{#1: } },
}
\newtcolorbox{probdefinition}[1]{
	colback=gray!10,
	colframe=gray!22,
	left=1mm,
	right=1mm,
	top=1mm,
	bottom=1mm,
	fonttitle=\bfseries,
	arc=2mm,
	leftrule=0mm,
	rightrule=1mm,
	toprule=0mm,
	bottomrule=1mm,
	notitle,
	before=\par\smallskip\noindent,
	before upper={\textbf{#1: } },
}

\title{Can NVIDIA Alpamayo2-Edge-Robotics Replace Nav2? Lessons from Testing a Vision-Language-Action Model for Indoor Navigation}

\usepackage{fontawesome5}
\definecolor{academicblue}{HTML}{1A5276}
\definecolor{emailgray}{HTML}{454545}
\definecolor{separatorgray}{HTML}{B0B0B0}

\hypersetup{
    colorlinks=true,
    linkcolor=academicblue,
    citecolor=academicblue,
    urlcolor=academicblue
}

\newcommand{\projecturl}{https://pablovalle.github.io/nav2-vs-alpamayo/}
\newcommand{\codeurl}{https://github.com/pablovalle/nav2-vs-alpamayo}

\author{
    \textbf{Pablo Valle$^{1}$} \qquad
    \textbf{Paola Roggero$^{1}$} \qquad
    \textbf{Julio Sebastian Zevallos$^{1}$} \\[6pt]
    \textbf{Miren Illarramendi$^{1}$} \qquad
    \textbf{Shaukat Ali$^{2}$} \qquad
    \textbf{Aitor Arrieta$^{1}$} \\[12pt]
    \small $^{1}$Mondragon University, Spain \\
    \small $^{2}$Simula Research Laboratory, Norway \\[6pt]
    \footnotesize\texttt{\{pvalle,millarramendi,aarrieta\}@mondragon.edu} \\
    \footnotesize\texttt{\{paola.roggero,juliosebastian.zeval\}@alumni.mondragon.edu} \\
    \footnotesize\texttt{shaukat@simula.no} \\\\
    \normalsize
    \href{\projecturl}{
        \faGlobe\enspace\textbf{Project Page}
    }
    \quad
    \textcolor{separatorgray}{\textbar}
    \quad
    \href{\codeurl}{
        \faGithub\enspace\textbf{Code}
    }
}

\usepackage{tcolorbox}
\usepackage{graphicx}
\usepackage{tikz}
\usepackage{lipsum}

\begin{document}
\maketitle
\vspace{-2em}
\begin{abstract}
Vision-Language-Action (VLA) models aim to guide autonomous robots directly from RGB observations and natural-language instructions without requiring prebuilt maps. NVIDIA recently introduced Alpamayo~2 Edge for Robotics and reported strong results on indoor route-following and object-goal navigation benchmarks. However, independent closed-loop evaluations comparing foundation VLA navigation against conventional modular stacks in realistic robotic setups remain limited. To this end, this paper presents an empirical comparison of zero-shot Alpamayo, Alpamayo wrapped with a reactive LiDAR safety shield (Alpamayo + shield), and a modular ROS~2 Nav2 baseline across two legged robots (the Unitree~G1 humanoid and the Unitree~Go2 quadruped), two simulators (MuJoCo and NVIDIA IsaacSim), two reconstructed buildings, six routes, and five unmapped obstacle scenarios across 540 closed-loop simulations, including 360 default-camera runs and 180 G1 camera-configuration runs. Under default cameras and a $0.60\,\text{m}$ collision-free criterion, Nav2 achieved 76.7\% success with zero falls, whereas Alpamayo reached 6.7\% and collided in 70.8\% of runs. Adding Nav2's reactive LiDAR shield worsened results, dropping success to 4.2\% while increasing collisions and falls. Matching the G1 camera to Alpamayo's benchmark setup raised success from 8.3\% to 43.3\%, still below Nav2 (70.0\%), and relaxing the arrival radius up to $5.0\,\text{m}$ showed the same conclusions. These results favor modular navigation for the mapped indoor routes evaluated and demonstrate how aggregate success rates can conceal regressions, physical collisions, and sensitivity to deployment configurations.

\end{abstract}

\section{Introduction}

On December~3, 2026, NVIDIA introduced \emph{Alpamayo 2 Edge for
Robotics}\footnote{\url{https://github.com/NVlabs/alpamayo2-edge-robotics}} (hereafter, Alpamayo), a Vision-Language-Action (VLA) model designed to guide autonomous robots, including humanoids and quadrupeds~\cite{tian2026alpamayo}. Given a navigation instruction and a short history of RGB images, Alpamayo predicts eight waypoints for a motion controller to follow. Its indoor navigation policy is designed to operate in unfamiliar buildings without requiring a floor plan or the coordinates of the destination~\cite{nvidia2026alpamayo2edgerobotics}. NVIDIA reports that Alpamayo achieved the highest success rate in each of its four route-following and object-goal navigation evaluations, despite having the fewest parameters among the compared models compared~\cite{tian2026alpamayo}. However, questions remain unanswered regarding its suitability for real-world robot navigation. First, even running a relatively small model of 2.6 billion parameters at each navigation decision may delay the robot's ability to respond to a newly observed obstacle, despite NVIDIA claiming this number of parameters to be relatively low. Second, differences in camera placement and robot dynamics across embodiments may require additional demonstrations and fine-tuning~\cite{tian2026alpamayo}. In NVIDIA's illustrative experiment with a simulated Unitree G1, fine-tuning barely changed how often the humanoid reached its goal (from 66.89\% to 66.51\%). Yet, in separate runs of the same 3,945 episodes, the collision-free success rate more than tripled, from 11.94\% to 40.08\%~\cite{nvidia2026g1navigation}.

An alternative to end-to-end VLA navigation, particularly in mapped indoor environments, is to use a foundation model to determine \emph{where} the robot should go, while delegating \emph{how} to get there to a conventional navigation stack (e.g., Nav2). Such an approach separates high-level reasoning from low-level navigation tasks. For this design, Gervet et al.~\cite{gervet2023navigating} found that a modular approach outperformed an end-to-end policy in object-goal navigation across six unfamiliar homes. However, to the best of our knowledge, no independent study has compared Alpamayo with a simple language-guided modular baseline in terms of both safety and navigation capabilities in the same indoor tasks. We compare a modular navigation system developed by a student and built on ROS 2 Nav2~\cite{macenski2020marathon2} with zero-shot Alpamayo, evaluating Alpamayo both with and without a reactive LiDAR safety layer. The Nav2 baseline uses a deterministic rule-based parser to resolve destination requests and plans a path to the corresponding metric goal on a prebuilt map. Alpamayo instead receives a deterministic natural-language route instruction generated from the corresponding obstacle-free path and predicts local waypoints from RGB observations. Although the broader system supports language-model-based intent recognition, this component is not evaluated in the reported comparison. 

We evaluated the three navigation configurations on 120 test cases combining six routes across two reconstructed university spaces, five obstacle scenarios, two robotic embodiments (i.e., Unitree G1 and Go2), and two simulators (i.e., MuJoCo and NVIDIA IsaacSim). Each configuration was executed once per test instance, resulting in 360 default-camera runs. A run was considered successful if the robot stopped within 0.60 m of the goal before the 300 s simulated-time limit, without physical contact or a fall. Nav2 achieved 92 collision-free successes (76.7\%), compared with 8 (6.7\%) for Alpamayo alone. When considering that the goal is reached independently of physical contact, while still excluding falls, Nav2 reached the goal in 99 runs (82.5\%), compared with  15 (12.5\%) for Alpamayo. Among the 12 test cases in which both approaches reached the goal, Nav2 took 81.1~s on average (3.78~s/m), compared with 157.1~s (7.66~s/m) for Alpamayo. Adding the safety layer did not improve performance since collision-free successes decreased to 5 (4.2\%), arrivals dropped to 9 (7.5\%), runs with physical contact increased from 85 (70.8\%) to 91 (75.8\%), and falls increased from 5 to 9.

To investigate the sensitivity of  Alpamayo to camera placement, we conducted 180 additional simulations using three alternative camera configurations on the Unitree~G1, bringing the total number of experimental runs to 540. On the same 60 G1 test cases, using the benchmark camera configuration increased collision-free success from 5 runs (8.3\%) with the default camera to 26 (43.3\%). Nav2 achieved 42 successes (70.0\%) on these same cases. These results show that camera configuration substantially affects zero-shot Alpamayo performance, although the benchmark configuration did not close the gap with Nav2. 

Overall, these results favor a modular navigation stack over zero-shot VLA navigation for the mapped indoor routes evaluated in this study. The results also highlight that camera configuration can substantially affect the performance of zero-shot VLA navigation and that adding a purely reactive safety filter does not necessarily improve safety when it is not coupled with an effective recovery or replanning mechanisms. 

\section{Background and Evaluated Approaches} \label{sec:Background}

\begin{figure}[ht]
    \centering
    \includegraphics[width=\textwidth]{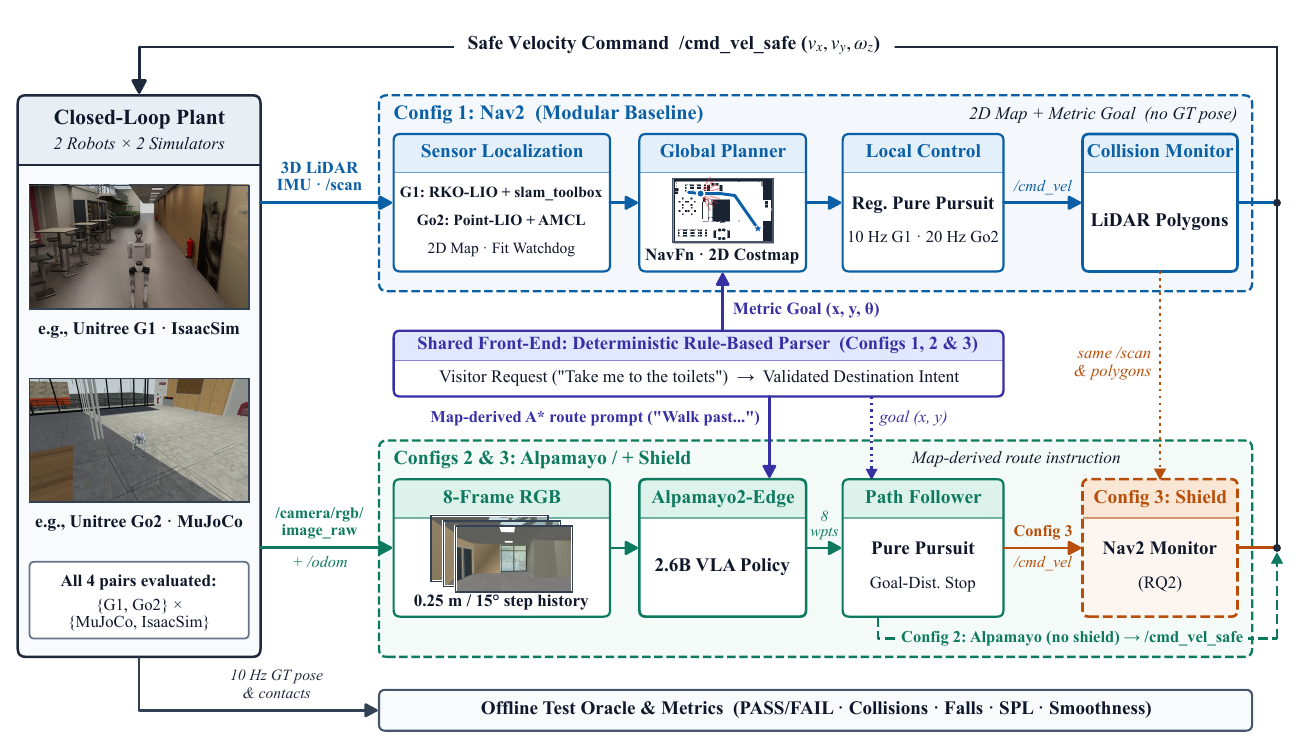}
    \caption{Closed-loop architecture of the three evaluated navigation approaches.}
    \label{fig:sut_architecture}
\end{figure}

To compare the three navigation configurations under identical simulation conditions, all approaches share the same closed-loop ROS~2 Humble simulation framework, robot-specific locomotion controllers, deterministic rule-based parser, safe velocity command interface (\texttt{/cmd\_vel\_safe}), and offline evaluation harness. Figure~\ref{fig:sut_architecture} illustrates the complete closed-loop architecture across the three evaluated configurations: the modular Nav2 baseline (Config~1), zero-shot Alpamayo (Config~2), and the hybrid Alpamayo + Shield variant (Config~3). Across all three configurations, the shared front-end parser converts a natural-language instruction (e.g., ``Take me to the toilets'') into a validated destination intent, checking that the destination is known and the requested action is permitted. Although the broader system can also use a language model to interpret user instructions, we use the same rule-based parser in all experiments so that the comparison focuses only on navigation. The three configurations differ in how they perceive the environment and translate that validated destination into motion commands. While Config~1 relies on onboard LiDAR--inertial localization, a prebuilt 2D occupancy map, and live LiDAR scans (Section~\ref{sec:nav2_stack}), Config~2 relies on RGB camera observations and a map-derived route instruction (Section~\ref{sec:alpamayo_stack}), and Config~3 adds Nav2's reactive LiDAR collision monitor to Alpamayo (Section~\ref{sec:shield_stack}).

\subsection{Modular Language-guided Navigation based on ROS~2 Nav2 (Config~1)}
\label{sec:nav2_stack}

Config~1 implements a modular ROS~2 navigation stack~\cite{macenski2020marathon2} integrated on the Unitree~G1 and Unitree~Go2 that separates destination resolution, localization, global planning, local trajectory tracking, and reactive collision monitoring. Given the validated destination from the shared rule-based parser, the navigation module resolves the target into a metric goal pose $(x, y, \theta)$ in the map frame.

In our setup, Nav2 navigates on a prebuilt 2D floor map using only onboard sensors (LiDAR and IMU), without access to simulator ground-truth poses, mirroring how a physical robot operates. Each robot estimates its position on the map using its standard sensor-based localization stack, where the Unitree~G1 combines RKO-LIO~\cite{malladi2026rkolio} with \texttt{slam\_toolbox}~\cite{macenski2021slam} over its simulated 3D LiDAR and IMU streams, while the Unitree~Go2 combines Point-LIO~\cite{he2023pointlio} with AMCL. On both robots, a watchdog continuously checks whether the live LiDAR scans still match the map and stops navigation if localization drifts. From this estimated pose, navigation proceeds in three stages. First, the NavFn global planner computes a collision-free path to the metric goal on a 2D costmap.\footnote{See the \href{https://raw.githubusercontent.com/ros-navigation/navigation2/humble/nav2_bringup/params/nav2_params.yaml}{Nav2 planner settings}.} Second, a Regulated Pure Pursuit controller~\cite{macenski2023regulated} follows that path and outputs velocity commands on \texttt{/cmd\_vel} ($10\,\text{Hz}$ for the G1 and $20\,\text{Hz}$ for the Go2). Finally, before reaching the locomotion controller, these commands pass through the ROS~2 \texttt{nav2\_collision\_monitor}~\cite{nav2collisionmonitor}, which checks live planar LiDAR scans (\texttt{/scan}) against robot-specific safety zones, slows or stops the robot near obstacles, and publishes the resulting commands $(v_x, v_y, \omega_z)$ on \texttt{/cmd\_vel\_safe}.

\subsection{Foundation-Model Visual Navigation: NVIDIA Alpamayo2-Edge-Robotics (Config~2)}
\label{sec:alpamayo_stack}

Config~2 replaces map-based localization, global planning, and LiDAR obstacle avoidance with NVIDIA Alpamayo2-Edge for Robotics, a 2.6-billion-parameter VLA navigation model~\cite{nvidia2026alpamayo2edgerobotics}. Internally, the model pairs a 2.44-billion-parameter vision-language backbone (Cosmos~3 Edge) that encodes the camera images and text instruction with a 200-million-parameter action expert that generates local trajectories through ten flow-matching steps, using a fixed random seed for reproducibility.
 
As shown in Figure~\ref{fig:sut_architecture}, Alpamayo, as input, receives a natural-language route instruction and a short history of RGB images. Although the model does not read the floor map directly, our system uses the prebuilt map, the robot's starting pose, and the destination from the shared parser to compute an obstacle-free A* path~\cite{hart1968formal} and turn it into a deterministic route prompt (e.g., ``Walk past...''). During navigation, an image buffer listens to the robot's front camera (\texttt{/camera/rgb/image\_raw}) and odometry (\texttt{/odom}), keeping the starting frame plus up to seven earlier frames captured whenever the robot moves $0.25\,\mathrm{m}$ or turns $15^\circ$. At each decision step, Alpamayo predicts eight short-term waypoints relative to the robot's current pose (position offsets and heading angle), where stationary waypoints signal a stop. A Pure Pursuit controller~\cite{coulter1992purepursuit} follows these waypoints and uses the destination coordinates $(x, y)$ together with \texttt{/odom} to track the remaining distance to the goal, slowing down and stopping the robot during the final approach. Since Config~2 runs without a safety shield, these velocity commands bypass the collision monitor and go directly to the locomotion controller on \texttt{/cmd\_vel\_safe}.

\subsection{Hybrid Reactive Safety Shield: Alpamayo + Shield (Config~3)}
\label{sec:shield_stack}

To test whether a simple classical safety layer can prevent VLA collisions without bringing back maps or path planning, Config~3 adds Nav2's reactive collision monitor on top of Alpamayo. Everything up to the Pure Pursuit controller remains identical to Config~2, including the shared parser, route prompt, image buffer, Alpamayo waypoint predictor, and goal-distance stopping. The only difference is that, instead of sending velocity commands directly to \texttt{/cmd\_vel\_safe}, the controller publishes them on \texttt{/cmd\_vel} to the same ROS~2 \texttt{nav2\_collision\_monitor} used in Config~1, sharing the same live LiDAR scan (\texttt{/scan}) and safety zones before forwarding the filtered commands to \texttt{/cmd\_vel\_safe}. Since this shield only slows down or stops the robot when nearby obstacles appear, without localizing, mapping, or planning a detour, Config~3 isolates whether a purely reactive safety filter can reduce collisions without hurting task completion.

\section{Experimental Setup}

\subsection{Research Questions}

 In our evaluation, we aimed to answer the following Research Questions (RQs):
    \begin{itemize}
        \item[\textbf{RQ1}] \textbf{-- Navigation Performance (Alpamayo vs.\ Nav2): \textit{How does zero-shot Alpamayo compare with a modular Nav2-based navigation stack for indoor robotic navigation?}} This RQ investigates the difference between Alpamayo and a conventional LiDAR-based navigation stack in indoor environments. We assess both approaches from three complementary perspectives: i) their overall navigation effectiveness, safety, efficiency, and motion smoothness; ii) how their relative performance changes across different robotic embodiments; and iii) how consistent their behavior remains across simulators with different visual and physical fidelity. We therefore decompose RQ1 into the following sub-questions:

        \begin{itemize}
            \item[\textbf{RQ1.1}] \textbf{-- Overall Comparison: \textit{How do Alpamayo and Nav2 compare overall in terms of task completion, collision safety, navigation efficiency, and motion smoothness?}} This sub-question evaluates the overall performance of both approaches across all evaluated routes, obstacle scenarios, robotic embodiments, and simulators. Beyond whether a robot reaches its destination and whether it does so without colliding, how efficiently it completes the route, and how smooth its resulting trajectory is.

            \item[\textbf{RQ1.2}] \textbf{-- Embodiment Effect: \textit{How does the robotic embodiment affect the relative performance of Alpamayo and Nav2?}} Robots differ substantially in locomotion dynamics, footprint stability, and camera viewpoint height. This subquestion examines whether a bipedal humanoid with an eye-level camera and a quadrupedal robot with a low ground-level camera favor different navigation approaches, helping clarify how strongly embodiment-specific characteristics influence zero-shot VLA navigation compared to a classical Nav2-based navigation system.

            \item[\textbf{RQ1.3}] \textbf{-- Simulator Fidelity Effect: \textit{How sensitive are Alpamayo and Nav2 to the simulation platform?}} Since VLAs depend directly on rendered RGB observations whereas classical stacks rely primarily on geometric range scans, simulator visual realism and physics modeling may affect the two approaches unevenly. This subquestion evaluates whether performance rankings and failure modes remain consistent between a lightweight physics simulator (MuJoCo) and a photorealistic simulator (NVIDIA IsaacSim).
        \end{itemize}

        \item[\textbf{RQ2}] \textbf{-- Effect of a Reactive Safety Shield: \textit{To what extent does adding a reactive LiDAR-based safety shield improve the safety of Alpamayo without degrading its navigation performance?}} A practical strategy for deploying learned navigation policies safely is to wrap them with a conventional collision monitor that slows down or halts the robot when nearby obstacles are detected. This RQ compares Alpamayo operating alone against Alpamayo paired with Nav2's reactive collision monitor. Specifically, we investigate whether this modular safety layer meaningfully reduces physical collisions and falls, and whether its reactive braking introduces unintended side effects such as lower completion rates, longer travel times, or degraded trajectory smoothness.

        \item[\textbf{RQ3}] \textbf{-- Camera Configuration Sensitivity: \textit{How sensitive is zero-shot Alpamayo on the Unitree G1 to the head-mounted RGB camera configuration?}} Unlike LiDAR-based stacks, VLA policies are tightly coupled to the camera viewpoint and optics seen during pretraining. To isolate this factor, we conduct a camera sensitivity analysis on the Unitree~G1 comparing four mounting configurations that vary camera height, tilt angle, field of view, and aspect ratio: 1) the robot's default tilted camera, 2) a level horizontal mount, 3) NVIDIA's physical G1 RealSense D455 mount, and 4) the official benchmark camera configuration of the pretrained Alpamayo model. Understanding this sensitivity is critical for determining how much of zero-shot VLA degradation stems from camera geometry mismatch rather than navigation capability itself.

        \item[\textbf{RQ4}] \textbf{-- Arrival Oracle sensitivity study: \textit{How do the comparative conclusions change when relaxing the arrival tolerance from a strict goal-reaching radius to the looser threshold used in Vision-and-Language Navigation benchmarks?}} Real-world indoor navigation requires stopping accurately near the intended destination. In contrast, standard Vision-and-Language Navigation (VLN-CE) benchmarks typically use a looser stopping radius because language instructions do not specify exact metric coordinates. This RQ examines how sensitive the evaluation outcomes are to the arrival oracle definition by re-evaluating all recorded executions under a range of arrival thresholds from a strict threshold ($0.60\,\text{m}$) up to $5.0\,\text{m}$, including the standard $3.0\,\text{m}$ VLN-CE threshold. This analysis distinguishes cases where Alpamayo fails to navigate to the target area from cases where it reaches the destination vicinity but fails to stop within tight metric bounds.
    \end{itemize}

\subsection{Robotic Platforms and Indoor Environments}
    \label{sec:platforms_envs}

To investigate whether VLAs generalize across hardware morphologies and simulation fidelity, our evaluation spans two legged robotic platforms, two physics simulators, and two real-world indoor environments. Choosing contrasting embodiments and simulators is essential because classical LiDAR-based navigation depends primarily on geometric range measurements, whereas VLAs rely directly on egocentric RGB observations, making their performance potentially sensitive to camera placement and viewpoint geometry~\cite{nvidia2026alpamayo2edgerobotics}.

\begin{figure}[ht]
    \centering
    \begin{subfigure}[b]{0.49\textwidth}
        \centering
        \includegraphics[width=\textwidth]{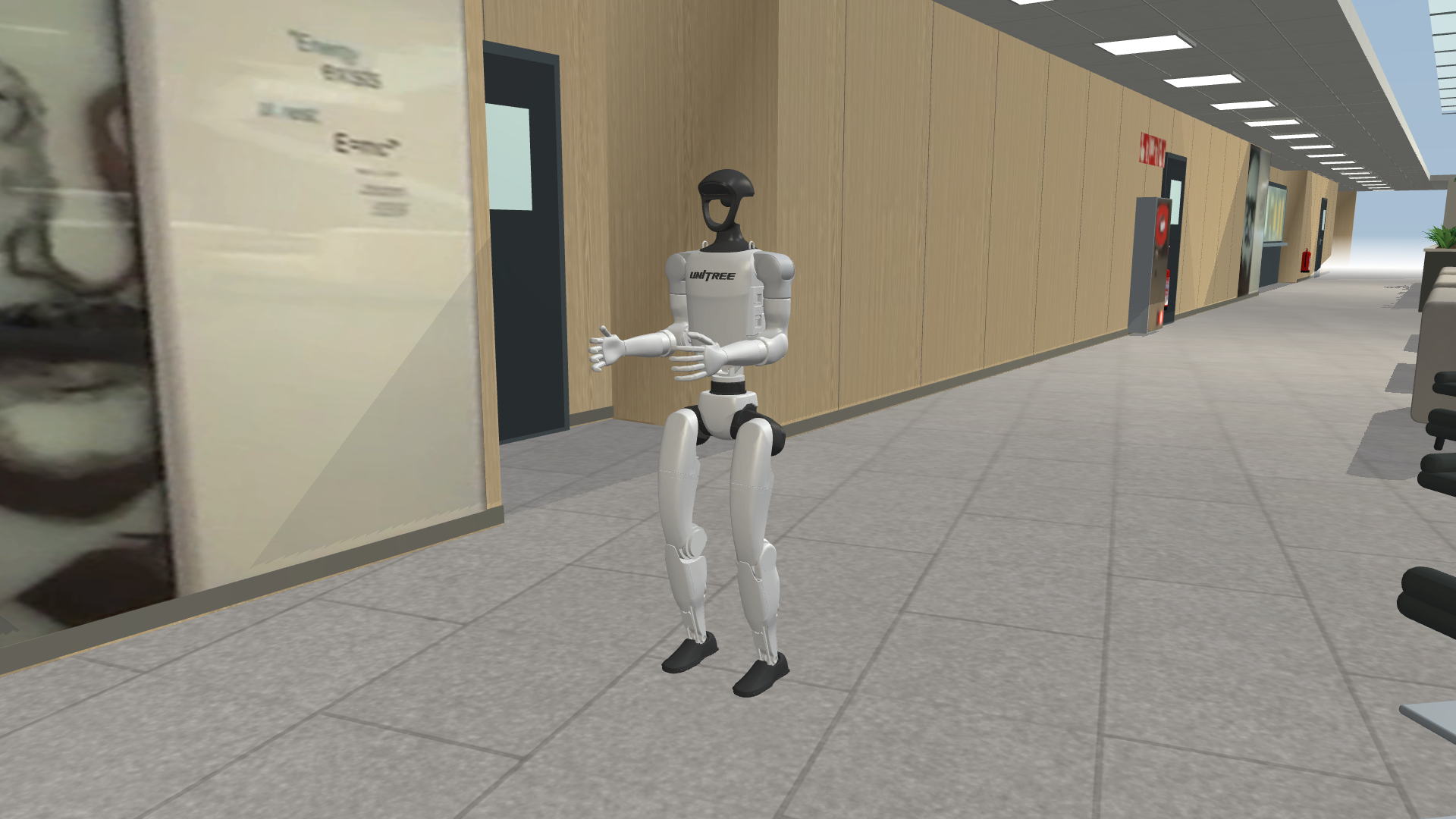}
        \caption{Unitree~G1 bipedal humanoid (1.32\,m tall).}
        \label{fig:robot_g1}
    \end{subfigure}
    \hfill
    \begin{subfigure}[b]{0.49\textwidth}
        \centering
        \includegraphics[width=\textwidth]{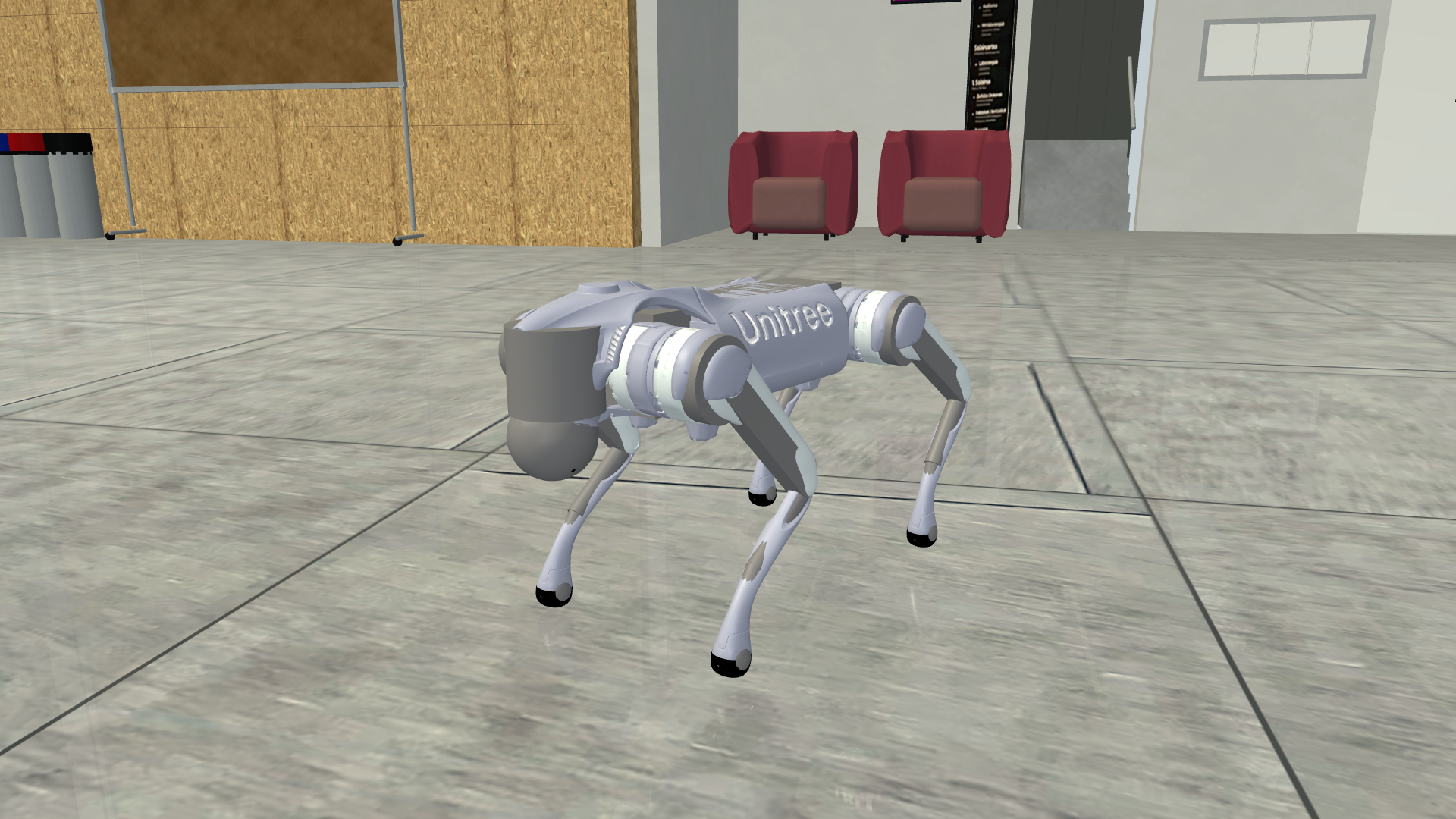}
        \caption{Unitree~Go2 quadruped (0.40\,m tall).}
        \label{fig:robot_go2}
    \end{subfigure}
    \caption{The two articulated robotic embodiments evaluated in our study, rendered inside our simulated campus environments: (a)~the Unitree~G1 humanoid in ``uni\_mainfloor'' and (b)~the Unitree~Go2 quadruped in ``uni\_hall''.}
    \label{fig:robots}
\end{figure}

We evaluate two commercially available legged robots with contrasting locomotion dynamics and sensor placements as shown in Figure~\ref{fig:robots}, namely the Unitree~Go2\footnote{\url{https://www.unitree.com/go2}} quadruped and the Unitree~G1\footnote{\url{https://www.unitree.com/g1}} bipedal humanoid. As shown in Figure~\ref{fig:robot_go2}, the Unitree~Go2 is a four-legged platform with a physical collision footprint radius of $0.36\,\text{m}$ and dynamically stable quadrupedal locomotion. It provides a planar LiDAR stream for localization and safety monitoring together with a low, forward-facing RGB camera mounted approximately $0.38\,\text{m}$ above the floor, with a $57.8^\circ$ horizontal field of view and $320 \times 240$ resolution. In contrast, the Unitree~G1 (Figure~\ref{fig:robot_g1}) is a bipedal humanoid with a $0.34\,\text{m}$ footprint radius driven by a reinforcement-learning walking policy. Bipedal locomotion introduces natural torso sway during turns and braking, making velocity tracking and close-quarters maneuvering more demanding than on a quadruped. At the same time, the G1's baseline head-mounted RGB camera (i.e., the ``normal'' preset in this study) sits near human eye level at $1.18\,\text{m}$ height, $-10^\circ$ downward pitch, $87.2^\circ$ horizontal FOV, and $320 \times 240$ resolution, providing a visual perspective substantially closer to the indoor navigation trajectories used to pretrain Alpamayo~\cite{nvidia2026alpamayo2edgerobotics} than that of the Unitree~Go2.

\begin{figure}[ht]
    \centering
    \begin{subfigure}[b]{0.49\textwidth}
        \centering
        \includegraphics[width=\textwidth]{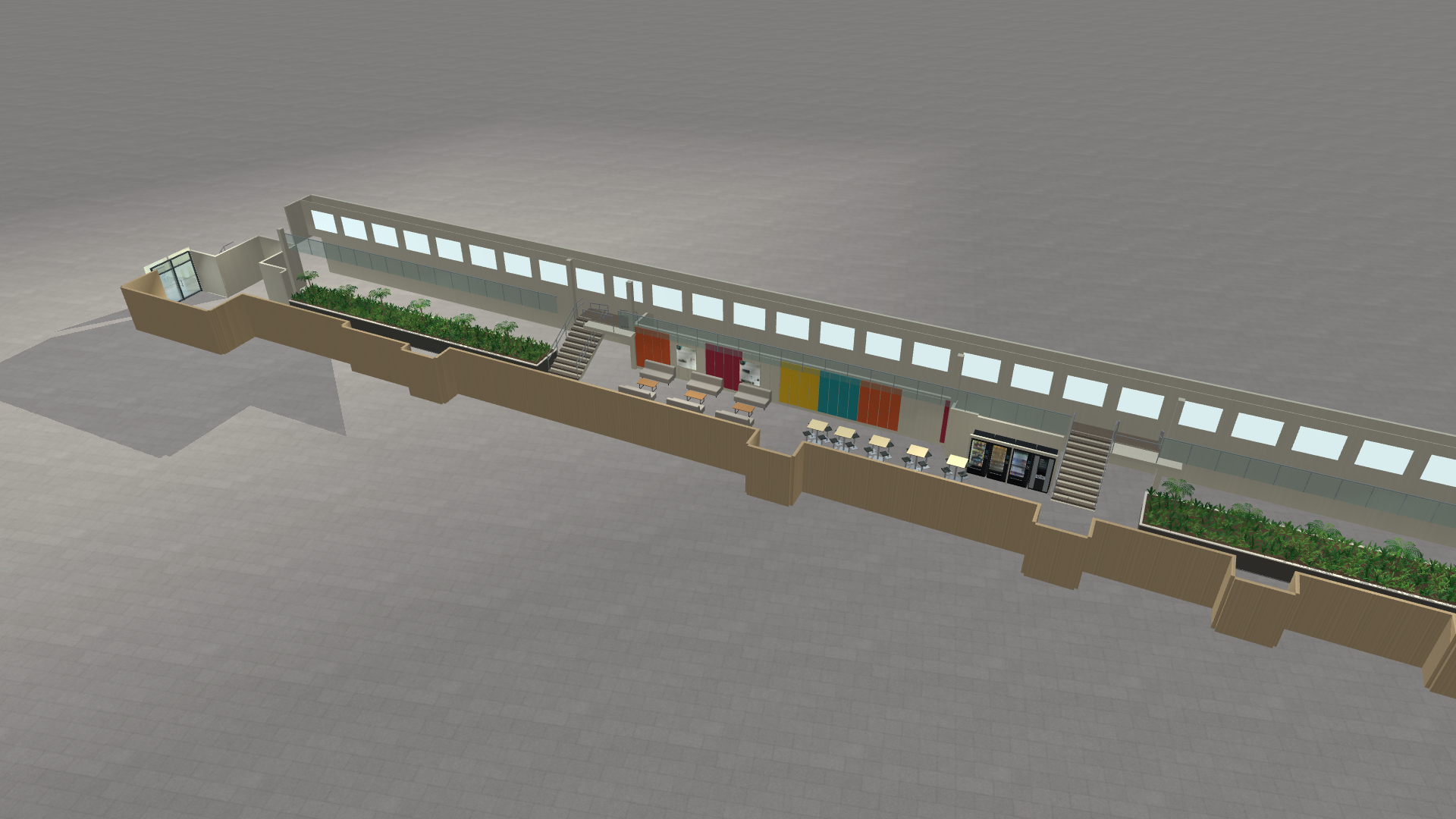}
        \caption{3D cutaway overview of ``uni\_mainfloor''.}
        \label{fig:env_mainfloor_3d}
    \end{subfigure}
    \hfill
    \begin{subfigure}[b]{0.49\textwidth}
        \centering
        \includegraphics[width=\textwidth]{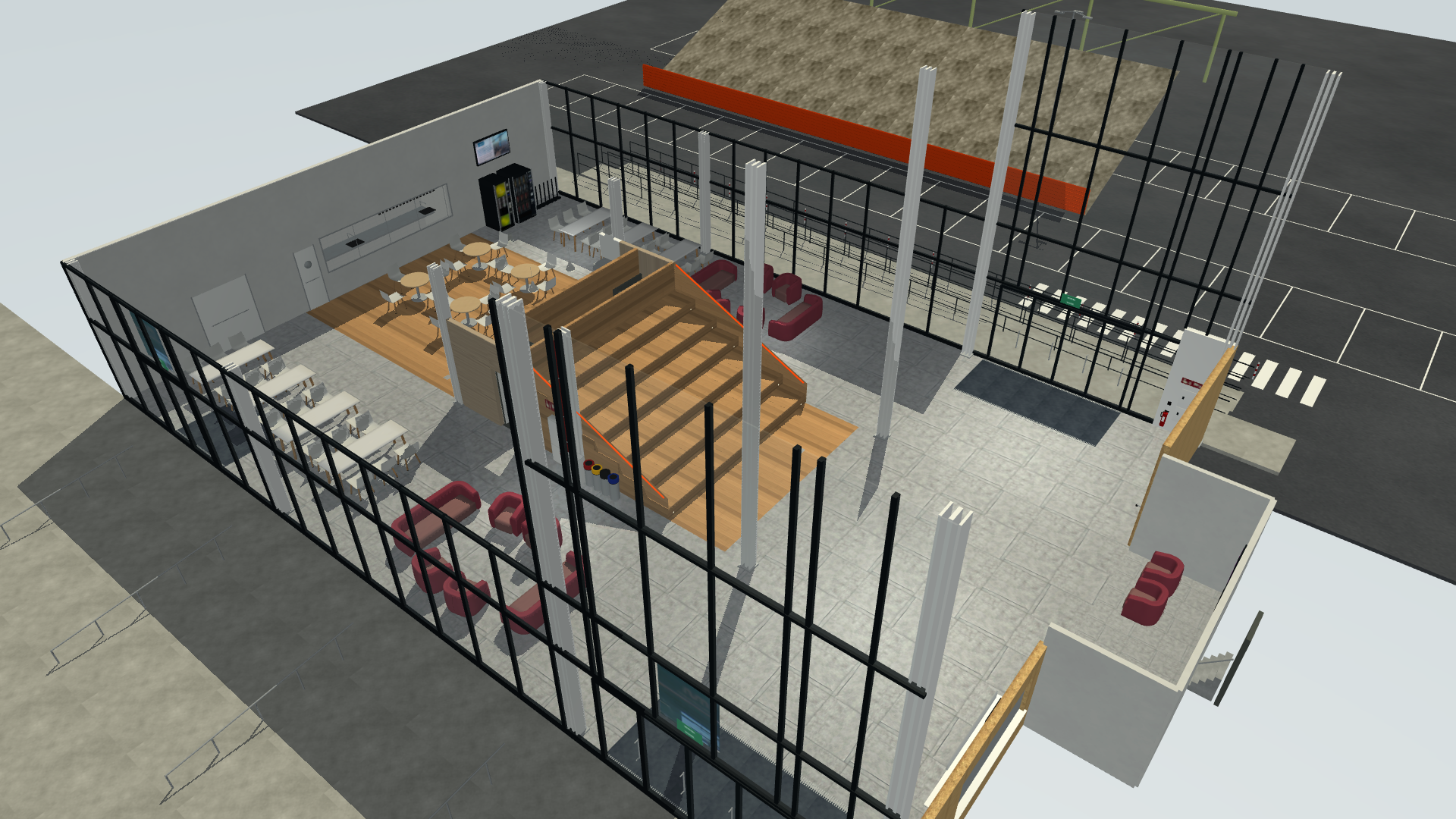}
        \caption{3D cutaway overview of ``uni\_hall''.}
        \label{fig:env_hall_3d}
    \end{subfigure}

    \vspace{0.5em}

    \begin{subfigure}[b]{0.49\textwidth}
        \centering
        \includegraphics[width=\textwidth]{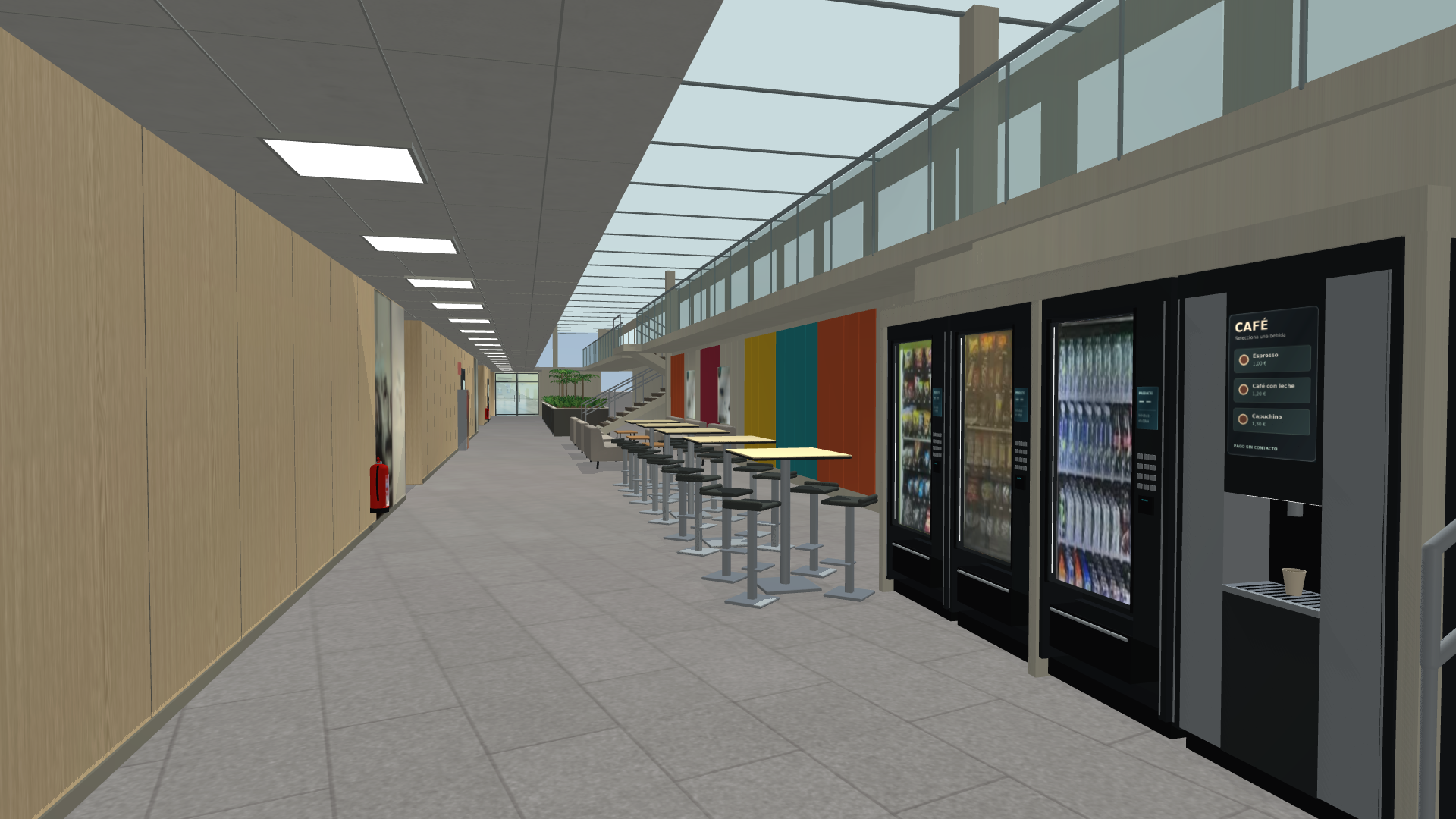}
        \caption{Interior corridor view of ``uni\_mainfloor''.}
        \label{fig:env_mainfloor_int}
    \end{subfigure}
    \hfill
    \begin{subfigure}[b]{0.49\textwidth}
        \centering
        \includegraphics[width=\textwidth]{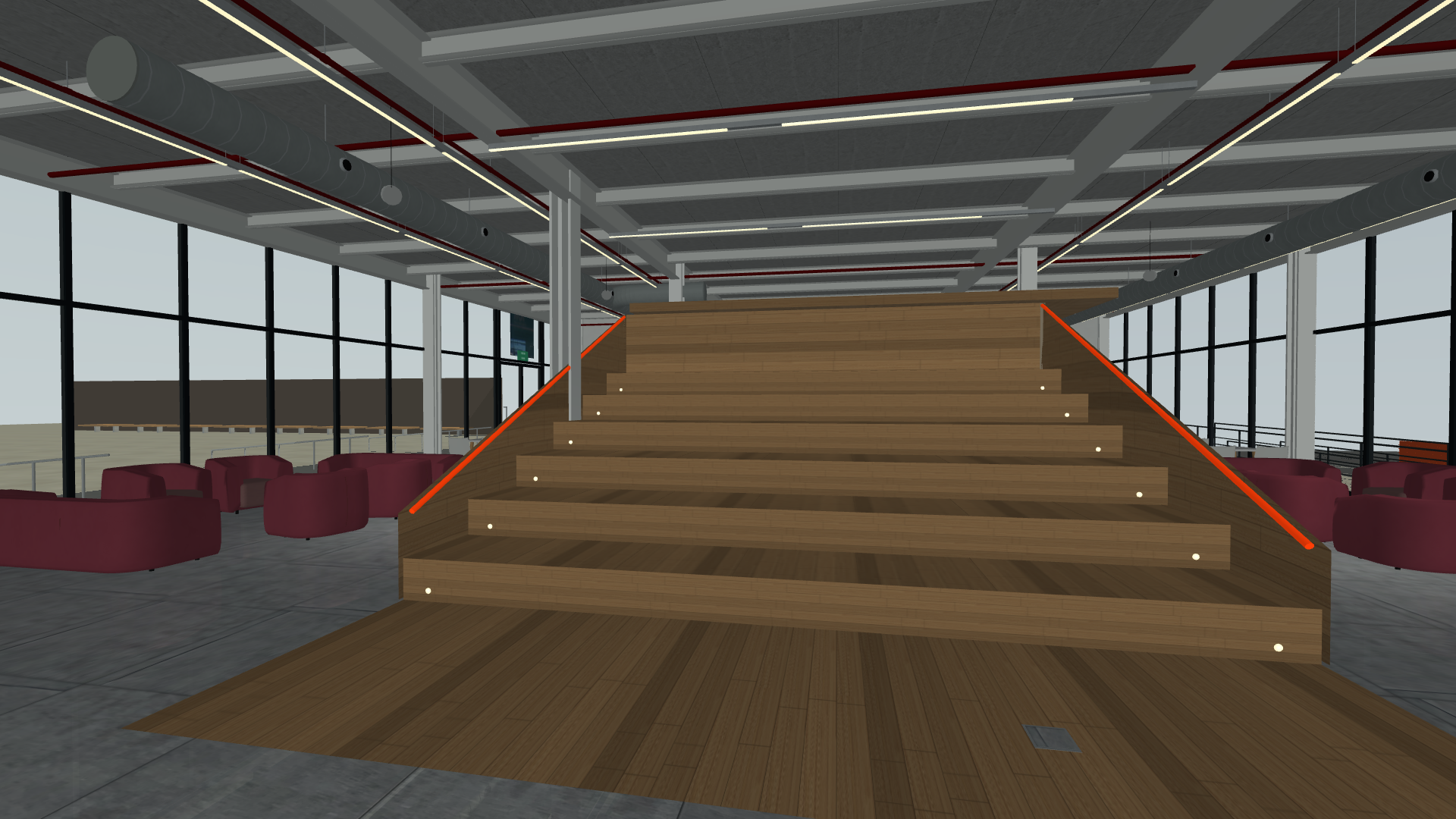}
        \caption{Interior atrium view of ``uni\_hall''.}
        \label{fig:env_hall_int}
    \end{subfigure}
    \caption{Reconstructed indoor campus environments used in our evaluation. Top row: ceiling-cutaway 3D views showing the full spatial layout of ``uni\_mainfloor''~(a) and ``uni\_hall''~(b). Bottom row: eye-level interior views illustrating the constrained corridor geometry with lateral furniture in ``uni\_mainfloor''~(c) and the wide, multi-zone open atrium featuring wooden bleachers and expansive glass facades in ``uni\_hall''~(d).}
    \label{fig:environments}
\end{figure}

To assess the sensitivity of both paradigms to visual and physical fidelity in RQ1.3, every test case is executed in two independent closed-loop simulators running the exact same ROS~2 navigation stack, MuJoCo~\cite{todorov2012mujoco} and NVIDIA IsaacSim~\cite{NVIDIA_Isaac_Sim}. MuJoCo provides fast, deterministic rigid-body physics paired with lightweight OpenGL/EGL rendering, whereas NVIDIA IsaacSim combines PhysX articulation dynamics with ``RaytracedLighting'' to produce photorealistic RGB observations. Running identical navigation software, maps, and obstacle layouts across both simulators allows us to decouple locomotion and control effects from the visual sim-to-sim domain gap. 

All simulations take place inside two indoor environments reconstructed from real-world LiDAR surveys and photographs of two spaces on a university campus (Figure~\ref{fig:environments}). The first environment, University Main Floor (``uni\_mainfloor'', Figures~\ref{fig:env_mainfloor_3d} and~\ref{fig:env_mainfloor_int}), is a long, narrow institutional corridor ($\approx 65\,\text{m}$ in length) bounded by oak-paneled office walls, recessed doorways, planters, staircases, a lounge seating area, and a vending-machine alcove. The second environment, University Hall (``uni\_hall'', Figures~\ref{fig:env_hall_3d} and~\ref{fig:env_hall_int}), is a wide, multi-zone public atrium featuring a reception counter, wooden bleachers, a cafeteria with round tables, lounge sofas, vending machines, recycling stations, and expansive glass facades overlooking exterior parking areas. The two reconstructed buildings present different navigation challenges. While in ``uni\_mainfloor'', the robot must navigate long corridors where objects on both sides leave little room to move, in ``uni\_hall'', the robot has more space to move around, but fewer walls to guide its path, therefore, it must rely on its sensor to properly localize itself and find its way, while dealing with reflections from large glass surfaces.

\subsection{Obstacle Scenarios and Test Suite Generation}
\label{sec:scenarios_suites}

Across both buildings, there are 70 directed origin--destination routes in total (28 in ``uni\_mainfloor'' and 42 in ``uni\_hall''). Exhaustively combining all 70 routes with our obstacle scenarios, embodiments, simulators, navigation stacks, and camera presets would require several thousand closed-loop simulations, which is computationally prohibitive given that a single Isaac~Sim episode with VLA inference takes several minutes of wall-clock time. Following standard practice in simulation-based robotics testing, we therefore construct a stratified evaluation suite that balances route diversity and obstacle complexity while keeping experimental cost tractable.

Specifically, we rank all 70 candidate routes by their obstacle-free A* path length on the 2D occupancy map and select six representative routes, three per building, covering short, medium, and long distances from $6.9\,\text{m}$ to $48.4\,\text{m}$, which are detailed with maps in Appendix~\ref{app:routes}. This selection ensures that every approach is tested on both short local maneuvers and long multi-turn paths. To specify each task fairly across approaches, every route pairs the exact metric goal pose $(x, y, \theta)$ given to Nav2 with a single deterministic natural-language route instruction given to Alpamayo at the start of the episode, following NVIDIA's official zero-shot protocol~\cite{nvidia2026alpamayo2edgerobotics}. Each instruction is generated once from the obstacle-free A* path and describes the initial turn, corridor directions, and visual landmarks at the destination. Crucially, the instructions never mention the unmapped obstacles added in scenarios \texttt{S1}--\texttt{S4}, so both Nav2 and Alpamayo must detect and avoid them online.

Each of the six routes is instantiated under five deterministic obstacle scenarios (S0--S4), generating a total of 30 different test cases (i.e., 15 per building), summarized in Table~\ref{tab:scenarios}. The five tiers are designed to progressively stress distinct perception and local-planning capabilities. Scenario S0 represents the clean nominal building without added furniture and establishes baseline navigation and instruction-following performance. Scenario S1 introduces an oblique-geometry obstacle into the navigable corridor, testing gradual lateral clearance adjustments. Scenario S2 forces sequential opposite-side replanning through a staggered chicane. Scenario S3 targets perception failure modes using low-height ($42.6\,\text{cm}$) or slim-profile furniture that can fall below eye-level cameras or generate sparse planar LiDAR returns. Finally, Scenario S4 combines two furniture assets to create a tight bottleneck along the nominal centerline, requiring a wider local detour. Crucially, none of these added obstacles appear in the static 2D SLAM occupancy map, so both Nav2 and Alpamayo must detect and avoid them online. Obstacle poses are generated once with a fixed random seed and reused identically across both simulators, both embodiments, and all navigation stacks. To guarantee that every test case is physically solvable for both platforms, our suite generator validates each placement on the occupancy grid eroded by the conservative robot footprint radius (i.e., $0.36\,\text{m}$, corresponding to the wider Unitree~Go2) plus an additional $0.08\,\text{m}$ safety margin, confirming the existence of a continuous collision-free path from start to goal.

\begin{table}[ht]
\centering
\caption{Summary of the five obstacle scenarios (\texttt{S0}--\texttt{S4}) instantiated across each of the six stratified routes (30 test cases in total).}
\label{tab:scenarios}
\begin{tabular}{llp{11.5cm}}
\toprule
\textbf{ID} & \textbf{Scenario} & \textbf{Unmapped Obstacle Configuration} \\
\midrule
\texttt{S0} & Clean & Nominal surveyed building with no added movable obstacles. \\
\texttt{S1} & Rotated seating & One seating obstacle, i.e., a rotated bench/sofa in ``uni\_mainfloor'' or armchair in ``uni\_hall'', angled $35^\circ$--$48^\circ$ protruding into the route boundary. \\
\texttt{S2} & Chicane & Two staggered furniture obstacles placed on opposite sides of the path, forcing an S-curve maneuver. \\
\texttt{S3} & Low/slim profile & One perception-challenging obstacle, a low coffee table ($42.6\,\text{cm}$ high) in ``uni\_mainfloor'' or a slim queue post in ``uni\_hall''.
\\
\texttt{S4} & Partial blockage & Two obstacles partially blocking the nominal centerline, requiring a wider detour around the obstruction. \\
\bottomrule
\end{tabular}
\end{table}

\begin{figure}[ht]
        \centering
        \begin{subfigure}[b]{0.49\textwidth}
            \centering
            \includegraphics[width=\textwidth]{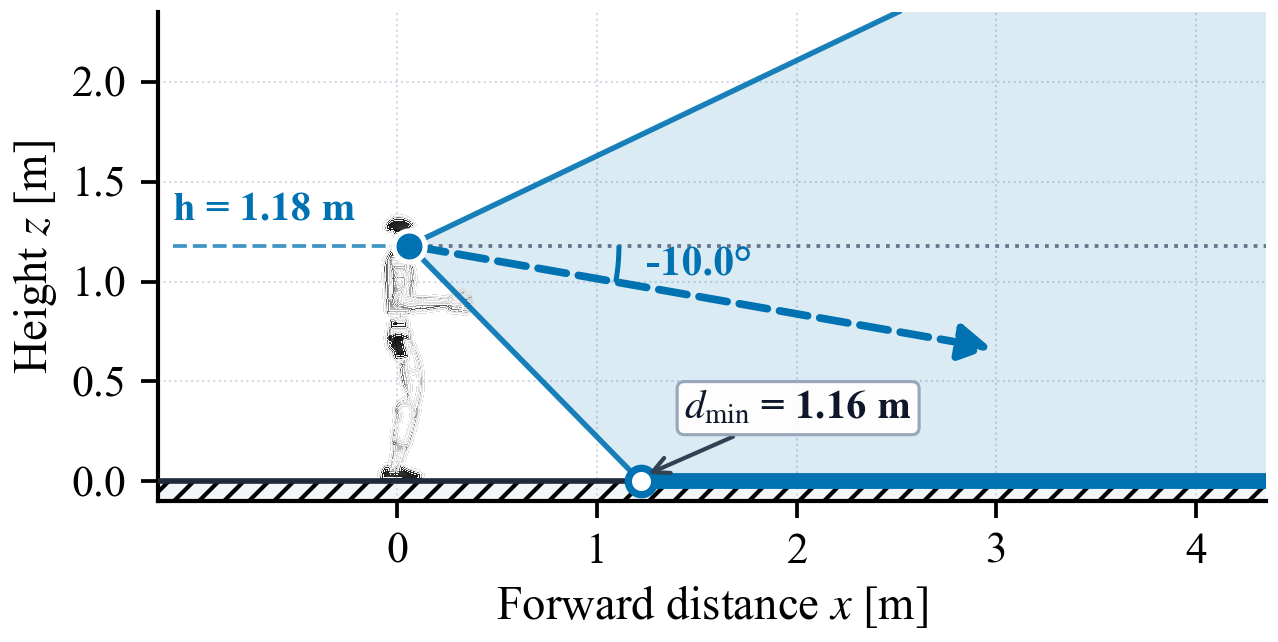}
            \caption{normal ($320\times240$, VFOV $71.1^\circ$).}
            \label{fig:cam_normal}
        \end{subfigure}
        \hfill
        \begin{subfigure}[b]{0.49\textwidth}
            \centering
            \includegraphics[width=\textwidth]{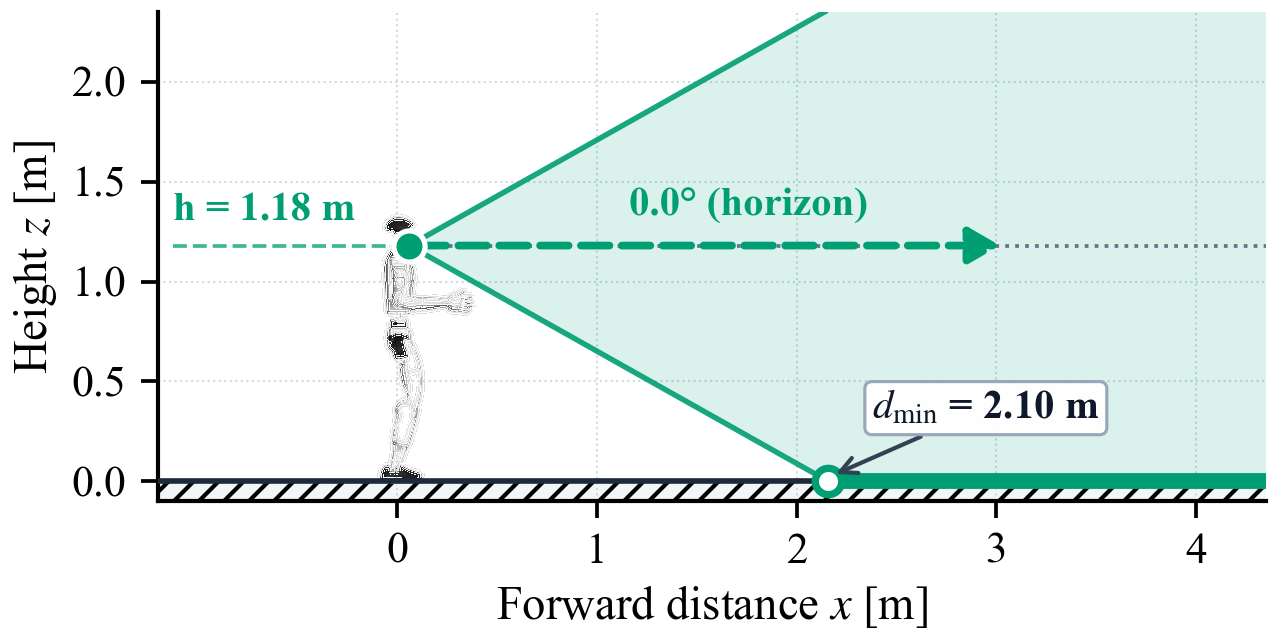}
            \caption{tilted\_up ($640\times360$, VFOV $58.7^\circ$).}
            \label{fig:cam_tilted_up}
        \end{subfigure}

        \vspace{0.6em}

        \begin{subfigure}[b]{0.49\textwidth}
            \centering
            \includegraphics[width=\textwidth]{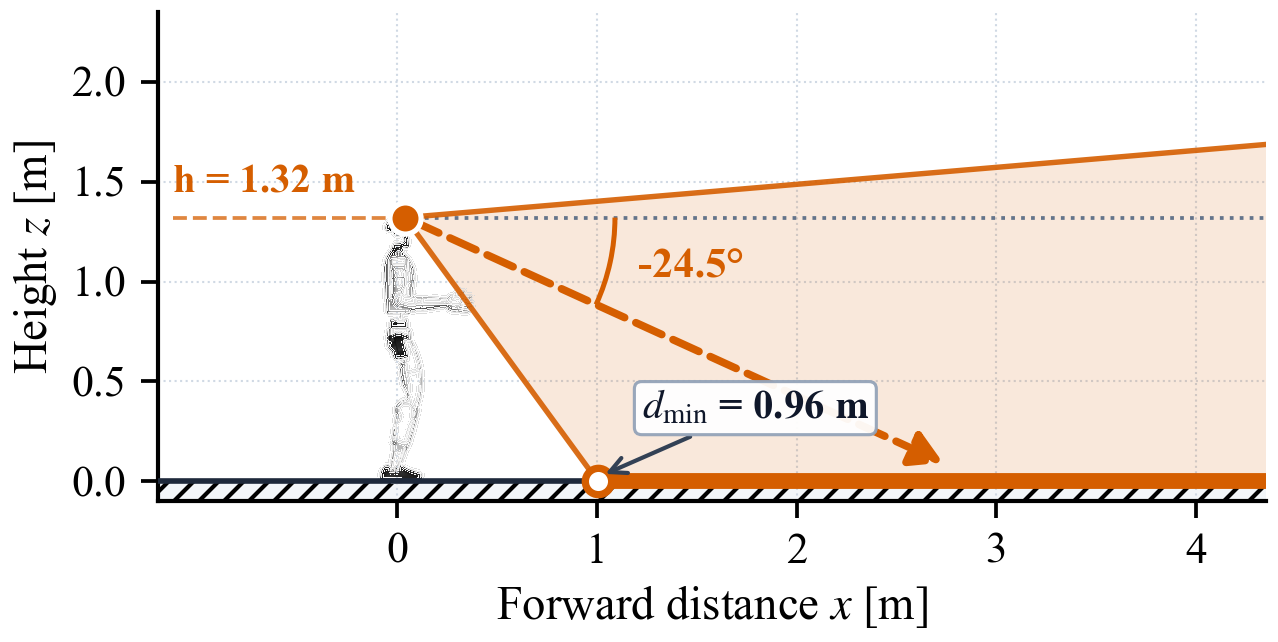}
            \caption{alpamayo\_g1\_d455 ($640\times360$, VFOV $58.7^\circ$).}
            \label{fig:cam_d455}
        \end{subfigure}
        \hfill
        \begin{subfigure}[b]{0.49\textwidth}
            \centering
            \includegraphics[width=\textwidth]{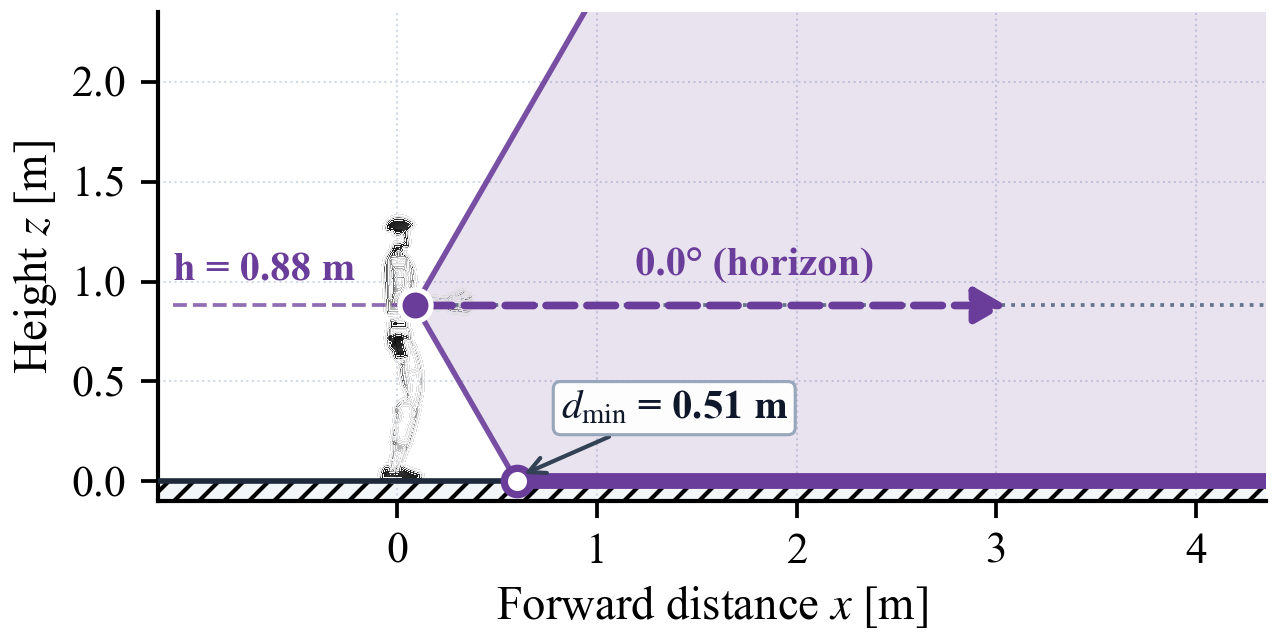}
            \caption{alpamayo\_benchmark ($720\times720$, VFOV $120.0^\circ$).}
            \label{fig:cam_benchmark}
        \end{subfigure}
        \caption{Side-view camera mounting geometries and vertical fields of view (VFOV) evaluated on the Unitree~G1 in RQ3, drawn to metric scale. Each subfigure depicts the mounting height $h$, optical-axis pitch relative to the horizontal (dotted line), vertical viewing frustum, and nearest visible floor distance $d_{\min}$ (thick floor bar).}
        \label{fig:camera_presets}
    \end{figure}

To answer RQ3 without confounding embodiment changes with camera geometry, we conduct a controlled camera sensitivity study exclusively on the Unitree~G1 for Alpamayo across all 30 test cases and both simulators, resulting in $30 \times 2 = 60$ executions per camera preset. Table~\ref{tab:camera_presets} and Figure~\ref{fig:camera_presets} detail the four evaluated head-camera mounts. The normal preset corresponds to the G1's default slightly downward-tilted camera used in RQ1--RQ2. The tilted\_up preset raises the pitch to $0^\circ$ at the same $1.18\,\text{m}$ height with a wider 16:9 frame (i.e., $90^\circ$ HFOV) to isolate the effect of horizon visibility. The alpamayo\_g1\_d455 preset reproduces NVIDIA's physical G1 RealSense D455 mounting geometry (i.e., $1.32\,\text{m}$ height, $-24.5^\circ$ pitch, $90^\circ$ HFOV)~\cite{nvidia2026g1navigation}. Finally, the alpamayo\_benchmark preset matches the official indoor benchmark camera of the pretrained Alpamayo checkpoint (i.e., $0.88\,\text{m}$ height, $0^\circ$ pitch, $120^\circ$ HFOV, $720 \times 720$ square resolution)~\cite{nvidia2026alpamayo2edgerobotics}, allowing us to isolate how much zero-shot degradation arises from camera-geometry mismatch relative to pretraining.

\begin{table}[ht]
\centering
\caption{Unitree G1 head-mounted RGB camera configurations evaluated in RQ3  (60 Alpamayo runs each).}
\label{tab:camera_presets}
\begin{tabular}{lcccc}
\toprule
\textbf{Preset} & \textbf{Height (m)} & \textbf{Pitch ($^\circ$)} & \textbf{HFOV ($^\circ$)} & \textbf{Resolution (Aspect)} \\
\midrule
\texttt{normal} (baseline)   & 1.18 & $-10.0$ & 87.2 & $320 \times 240$ (4:3) \\
\texttt{tilted\_up}          & 1.18 & $\phantom{-}0.0$ & 90.0  & $640 \times 360$ (16:9) \\
\texttt{alpamayo\_g1\_d455}  & 1.32 & $-24.5$ & 90.0  & $640 \times 360$ (16:9) \\
\texttt{alpamayo\_benchmark} & 0.88 & $\phantom{-}0.0$ & 120.0 & $720 \times 720$ (1:1) \\
\bottomrule
\end{tabular}
\end{table}

\subsection{Evaluation Metrics and Test Oracles}
\label{sec:metrics_oracles}

We selected our test oracles and metrics to measure not only whether a robot reaches its destination, but also whether it does so safely, efficiently, and smoothly. All metrics are computed offline from simulator contact reports and the robot's ground-truth planar trajectory $(t, x, y, \psi)$ logged at $10\,\text{Hz}$. Each episode has a fixed budget of $300\,\text{s}$ of simulated time. Under our primary test oracle ($R = 0.60\,\text{m}$), used in RQ1--RQ3, a run is graded as PASS if and only if three conditions hold: (i)~the robot finishes stationary within $0.60\,\text{m}$ of the target destination $(x^*, y^*)$ before the $300\,\text{s}$ limit for a period of at least 3 seconds, (ii)~the physics engine records zero physical contact steps with walls or obstacles (measured via MuJoCo contact penetration and IsaacSim PhysX \texttt{ContactReportAPI}), and (iii)~the robot never enters predefined map keep-out zones (e.g., restricted stair or planter boundaries). Any run that ends outside $0.60\,\text{m}$, times out, aborts, registers any physical contact, or violates a keep-out zone is graded as FAIL. Runs in which the robot loses balance and falls terminate immediately and are counted explicitly as physical falls.

Since indoor navigation requires stopping accurately near a destination, whereas standard Vision-and-Language Navigation benchmarks typically use a looser $3.0\,\text{m}$ threshold~\cite{krantz2020beyond}, RQ4 re-evaluates all recorded executions offline while expanding the arrival radius $R$ from $0.60\,\text{m}$ to $5.0\,\text{m}$. At each radius $R$, a non-falling, non-aborted run counts as an arrival (\textbf{ARR}) if its final pose ends within $R$ ($e_{xy} \le R$), and as a collision-free success (PASS) if it also incurs zero physical contacts and zero keep-out zone violations. To separate runs that never approached the target from those that passed near it without stopping, we also compute the Oracle Success Rate (OSR)~\cite{krantz2020beyond}, defined as the share of runs whose trajectory comes within $R$ of the goal at any point during the episode.

Across RQ1--RQ4, we group our evaluation metrics into three categories:
\begin{itemize}
    \item \textbf{Effectiveness and safety:} Collision-Free Success Rate (PASS), Arrival Rate (ARR) regardless of collisions, Oracle Success Rate (OSR), Collision Rate (COLL, percentage of runs with at least one physical contact), Physical Fall Count, mean contact duration (Contact, in $\text{s}$), and low-speed stalling (Stuck, percentage and duration of episode time spent nearly stationary). Comparing ARR against PASS is especially informative because a robot can reach the goal while scraping walls or furniture, which collision-agnostic metrics hide.
    
    \item \textbf{Accuracy and efficiency:} Mean and median final distance error to the goal (Err, in $\text{m}$), Success weighted by Path Length ($\text{SPL} = \frac{1}{N}\sum_{i=1}^{N} S_i \frac{\ell_i}{\max(\ell_i, p_i)}$)~\cite{anderson2018evaluation}, where $S_i \in \{0, 1\}$ indicates arrival within $R$, $\ell_i$ is the shortest feasible route length, and $p_i$ is the distance traveled, and arrival time (Time, in $\text{s}$). Since our six routes range from $6.9\,\text{m}$ to $48.4\,\text{m}$, averaging raw times over different sets of completed routes can favor an approach that only finishes short routes, we complement raw arrival time with distance-normalized travel pace and matched-case comparisons over identical test cases completed by both approaches. We compute the mean arrival time for each approach using only successfully completed runs, excluding failed runs from the calculation.
    
    \item \textbf{Motion smoothness:} Since jerky or oscillatory motion harms passenger comfort, bipedal stability, and hardware longevity~\cite{flash1985coordination}, we resample each $10\,\text{Hz}$ trajectory onto a uniform $0.1\,\text{s}$ grid, apply a Savitzky--Golay filter~\cite{savitzky1964smoothing} to reduce differentiation noise, and compute the root-mean-square planar jerk (Jerk, in $\text{m/s}^3$) and path-normalized heading oscillation (Osc., $\sum |\Delta \psi| / p$, in $\text{rad/m}$), where lower values indicate smoother, more controlled motion.
\end{itemize}

\subsection{Experimental Procedure and Execution Platform}
\label{sec:procedure_platform}

Our experimental setup consists of three structured stages totaling 540 closed-loop simulations. In the first stage corresponding to RQ1 and RQ2, we execute all $30 \text{ test cases} \times 2 \text{ robots} \times 2 \text{ simulators} \times 3 \text{ navigation approaches} = 360$ core runs using the baseline camera configurations. In the second stage, which corresponds to RQ3, we execute Alpamayo under the remaining three Unitree~G1 camera presets (i.e., \texttt{tilted\_up}, \texttt{alpamayo\_g1\_d455}, and \texttt{alpamayo\_benchmark}) across all 30 test cases and both simulators ($3 \times 60 = 180$ additional runs), comparing them directly against the 60 \texttt{normal} camera G1 Alpamayo runs and the 60 G1 Nav2 runs from Stage~1. Finally, Stage~3 performs the offline multi-radius oracle re-evaluation corresponding to RQ4 over the saved trajectories and run records without needing any additional simulations.

To ensure a fair comparison between Nav2 and Alpamayo, all three evaluated stacks share the exact same ROS~2 front-end and differ only in their respective planning, control, and safety layers as explained in Section~\ref{sec:Background}. To evaluate Alpamayo's own stopping decisions fairly while avoiding unnecessary timeouts, an episode terminates cleanly either when the model sustains a stationary stop prediction ($\max\sqrt{x^2+y^2} < 0.10\,\text{m}$ and $\max|\psi| < 0.12\,\text{rad}$ across at least three fresh plans over $3.0\,\text{s}$) or when the robot enters within $0.58\,\text{m}$ of the target pose (just inside the $0.60\,\text{m}$ oracle threshold).

All experiments were executed on a 64-bit Ubuntu~24.04.5~LTS server equipped with an AMD EPYC~7773X processor (48 logical CPUs, $251\,\text{GiB}$ RAM) and two dedicated NVIDIA RTX~A6000 GPUs ($48\,\text{GB}$ VRAM each), running inside isolated Docker containers with ROS~2 Humble, Python~3.12, PyTorch~2.8.0, and CUDA~12.8. To prevent GPU resource contention and avoid artificial inference-timeout stalls during closed-loop control, each physical GPU hosted at most one Alpamayo HTTP inference server and one IsaacSim simulation worker concurrently, while lightweight MuJoCo workers executed in parallel on CPU/EGL. For every run, the benchmark harness archived structured summary metrics, $10\,\text{Hz}$ trajectories, full ROS~2 execution logs, and MP4 videos to enable detailed post-hoc failure inspection and full experimental reproducibility.

 \section{Results}
\label{sec:results}

We evaluated each navigation approach on 120 test cases which combined six routes, five obstacle scenarios, two robotic embodiments, and two simulators. The 360 executions run with the default camera configurations answer RQ1, RQ2, and RQ4. To answer RQ3, we repeated the 60 Unitree~G1 test cases across three additional head-mounted camera configurations for unshielded Alpamayo, adding 180 executions for a total of 540 closed-loop simulations.

\subsection{RQ1 -- Navigation Performance (Alpamayo vs.\ Nav2)}
\label{sec:rq1}

In this RQ we directly compare the navigation performance of Alpamayo against Nav2.

\subsubsection{RQ1.1 -- Overall Comparison}
\label{sec:rq11}

Table~\ref{tab:rq11} summarizes the overall performance of Nav2 and zero-shot Alpamayo across all 120 test cases. We classified an execution as successful (i.e., PASS) when the robot finishes within $0.6\,\text{m}$ of the destination within $300\,\text{s}$ of simulated time without colliding or falling. Under this criterion, Nav2 succeeded in 92 cases (76.7\%), whereas Alpamayo succeeded in only eight (6.7\%). Moreover, seven of Alpamayo's eight successful executions were also completed by Nav2. Across the 86 test cases where the two systems produced different verdicts, 85 favored Nav2 and only one favored Alpamayo, showing a consistent advantage for the modular stack across the test suite.

\begin{table}[ht]
\centering
\caption{Overall navigation performance of Nav2 and Alpamayo across the 120 default-camera test cases. PASS, ARR, and COLL report percentages with execution counts in parentheses; falls are
counted as failures. Time and pace are averaged over arriving executions. Bold values indicate the better result within the pair, and arrows indicate whether higher ($\uparrow$) or lower ($\downarrow$)
values are preferable.}
\label{tab:rq11}
\begingroup\footnotesize
\setlength{\tabcolsep}{1.25pt}
\renewcommand{\arraystretch}{1.13}
\begin{tabular*}{\linewidth}{@{\extracolsep{\fill}}llccccccccc@{}}
\toprule
\textbf{Approach} & \textbf{Runs} & \textbf{PASS $\uparrow$} & \textbf{ARR $\uparrow$} & \textbf{COLL $\downarrow$} & \textbf{Falls $\downarrow$} & \textbf{SPL $\uparrow$} & \textbf{Err (m)
$\downarrow$} & \textbf{Time / Pace $\downarrow$} & \textbf{Jerk $\downarrow$} & \textbf{Osc.\ $\downarrow$} \\
 &  & \% ($n$) & \% ($n$) & \% ($n$) & $n$ (\%) & Mean & Mean / med. & s / s\,m$^{-1}$ & m/s$^3$ & rad/m \\
\midrule
Nav2 & 120 & \textbf{76.7} (92) & \textbf{82.5} (99) & \textbf{5.8} (7) & \textbf{0} (0.0) & \textbf{0.76} & \textbf{3.79} / \textbf{0.18} & \textbf{82.2} / \textbf{3.66} & \textbf{2.05} &
\textbf{0.77} \\
Alpamayo & 120 & 6.7 (8) & 12.5 (15) & 70.8 (85) & 5 (4.2) & 0.08 & 13.29 / 11.91 & 156.0 / 7.22 & 3.36 & 1.67 \\
\bottomrule
\end{tabular*}\par
\endgroup
\end{table}

To check whether this gap was mainly caused by the strict collision-free requirement, we also measured all goal arrivals regardless of contact (i.e., ARR) where Nav2 reached the destination in 99 executions (82.5\%) whereas Alpamayo in only 15 (12.5\%) cases.Therefore, the strict pass criterion excluded exactly seven arrivals for each approach. For Alpamayo, all seven excluded arrivals involved physical contact, whereas for Nav2 five involved physical contact (three on G1 and two on Go2) and two on G1 (scenario \texttt{S4} in ``uni\_mainfloor'' across both simulators) arrived without physical contact but entered a map keep-out zone. Although those seven exclusions represented nearly half of Alpamayo's arrivals, 46.7\% versus 7.1\% for Nav2, the difference between the two approaches remained 84 test cases in favor of Nav2. The reason is that Alpamayo showed a high number of collisions, colliding in 85 executions (70.8\%), compared with 7 (5.8\%) for Nav2. In addition, in 78 of those 85 colliding runs it also failed to reach the destination. Moreover, five Alpamayo executions also ended in a fall, whereas Nav2 recorded none. This safety gap was already evident without altering the environment by adding objects in the trajectory, since in the obstacle-free baseline (\texttt{S0}), Alpamayo collided in the exact same proportion as in the full set of executions, in 17 of 24 (70.8\%), and passed only one, whereas Nav2 completed 23 of 24 without collision (zero collisions), showing its high performance for robot navigation.

Final distance error followed the same trend. Nav2 ended closer to the destination in 106 of the 120 test cases, achieving a median final error of $0.18\,\text{m}$ and a mean of $3.79\,\text{m}$, pulled up only by the 21 runs that did not arrive. In contrast, Alpamayo typically terminated far from the target, with a median error of $11.91\,\text{m}$ and a mean of $13.29\,\text{m}$. Navigation efficiency, travel speed, and trajectory smoothness also clearly favored Nav2. Nav2 reached a mean SPL of 0.76 versus 0.08 for Alpamayo, since non-arrivals score zero. This difference reflects both higher task completion and more direct paths. Across all arriving runs, Nav2 reached the goal in $82.2\,\text{s}$ on average ($3.66\,\text{s/m}$), whereas Alpamayo required $156.0\,\text{s}$ ($7.22\,\text{s/m}$), moving nearly twice as slowly per meter of nominal route. Comparing navigation time strictly on the 12 test cases in which both approaches arrived also confirms this advantage since Nav2 arrived faster in 10 of the 12 cases, averaging $81.1\,\text{s}$ ($3.78\,\text{s/m}$) compared with $157.1\,\text{s}$ ($7.66\,\text{s/m}$) for Alpamayo. Likewise, Nav2 produced smoother motion in almost every run, achieving lower root-mean-square planar jerk in 117 of 120 cases ($2.05$ vs.\ $3.36\,\text{m/s}^3$) and lower cumulative heading change per meter in 114 of 120 cases ($0.77$ vs.\ $1.67\,\text{rad/m}$), meaning Alpamayo turned more than twice as much per meter traveled as Nav2. Therefore, this sub-question can be answered as follows:

 \begin{custombox}{Answer to RQ1.1}
Nav2 outperformed zero-shot Alpamayo across all evaluated metrics, achieving 11.45 times higher collision-free completion, 12.21 times fewer collisions and 0 vs.\ 5 falls, 9.50 times higher path efficiency, and overall smoother motion. It also ended much closer to the goal with a median error of $0.18\,\text{m}$ vs.\ $11.91\,\text{m}$ and reached the destination nearly twice as fast.
\end{custombox}

\subsubsection{RQ1.2 -- Embodiment Effect}
\label{sec:rq12}

When comparing both approaches across the two robotic embodiments (Table~\ref{tab:rq12}), Nav2 benefited clearly from the greater physical stability of the quadrupedal Unitree~Go2, increasing its collision-free completion from 42 cases (70.0\%) on the bipedal Unitree~G1 to 50 cases (83.3\%) on Go2, while reducing collisions from 4 (6.7\%) to 3 (5.0\%) and lowering median final error from $0.19\,\text{m}$ to $0.16\,\text{m}$. Of the five G1 Nav2 arrivals excluded from PASS (47 ARR vs.\ 42 PASS), three involved physical contact and two (\texttt{S4} in ``uni\_mainfloor'') entered a map keep-out zone without physical contact, while the fourth colliding G1 run timed out without arriving. Alpamayo moved in the opposite direction since its collision-free completions declined from 5 (8.3\%) on G1 to 3 (5.0\%) on Go2, and its arrivals dropped from 11 (18.3\%) to 4 (6.7\%). As a result, Nav2's lead in PASS rate increased from 61.7\% on G1 to 78.3\% on Go2.

\begin{table}[ht]
\centering
\caption{Navigation performance by robotic embodiment across the 60 test cases per platform (RQ1.2). PASS, ARR, and COLL report percentages with counts in parentheses; time and pace are averaged over
arriving executions. Bold values indicate the better result within each embodiment pair, and arrows indicate whether higher ($\uparrow$) or lower ($\downarrow$) values are preferable.}
\label{tab:rq12}
\begingroup\footnotesize
\setlength{\tabcolsep}{1.25pt}
\renewcommand{\arraystretch}{1.13}
\begin{tabular*}{\linewidth}{@{\extracolsep{\fill}}llccccccccc@{}}
\toprule
\textbf{Approach} & \textbf{Robot} & \textbf{PASS $\uparrow$} & \textbf{ARR $\uparrow$} & \textbf{COLL $\downarrow$} & \textbf{Falls $\downarrow$} & \textbf{SPL $\uparrow$} & \textbf{Err (m)
$\downarrow$} & \textbf{Time / Pace $\downarrow$} & \textbf{Jerk $\downarrow$} & \textbf{Osc.\ $\downarrow$} \\
 &  & \% ($n$) & \% ($n$) & \% ($n$) & $n$ (\%) & Mean & Mean / med. & s / s\,m$^{-1}$ & m/s$^3$ & rad/m \\
\midrule
Nav2 & G1 & \textbf{70.0} (42) & \textbf{78.3} (47) & \textbf{6.7} (4) & \textbf{0} (0.0) & \textbf{0.69} & \textbf{4.23} / \textbf{0.19} & \textbf{93.2} / \textbf{3.99} & \textbf{3.30} & \textbf{1.04}
\\
Alpamayo & G1 & 8.3 (5) & 18.3 (11) & 83.3 (50) & 3 (5.0) & 0.12 & 12.64 / 9.30 & 193.3 / 7.11 & 3.69 & 1.81 \\
\addlinespace[3pt]
Nav2 & Go2 & \textbf{83.3} (50) & \textbf{86.7} (52) & \textbf{5.0} (3) & \textbf{0} (0.0) & \textbf{0.83} & \textbf{3.34} / \textbf{0.16} & 72.2 / \textbf{3.37} & \textbf{0.80} & \textbf{0.50} \\
Alpamayo & Go2 & 5.0 (3) & 6.7 (4) & 58.3 (35) & 2 (3.3) & 0.05 & 13.95 / 13.80 & \textbf{53.4} / 7.54 & 3.03 & 1.53 \\
\bottomrule
\end{tabular*}\par
\endgroup
\end{table}

Looking closer at Table~\ref{tab:rq12}, although Alpamayo collided in fewer runs on Go2 than on G1 (35 vs.\ 50), this reduction did not reflect safer navigation; instead, it coincided with fewer arrivals (4 vs.\ 11) and a larger median final distance to the goal ($13.80\,\text{m}$ vs.\ $9.30\,\text{m}$), meaning that the robot stopped earlier or moved away from the goal rather than navigating safely. Second, Alpamayo's raw mean arrival time on Go2 appears shorter than Nav2's ($53.4$ vs.\ $72.2\,\text{s}$). However, all four of Alpamayo's Go2 arrivals occurred on the shortest route (\texttt{bleachers} $\to$ \texttt{reception}), yielding a mean nominal route length of $7.1\,\text{m}$ compared with $23.3\,\text{m}$ across Nav2's 52 arrivals. Once normalized by distance, Alpamayo moved more than twice as slowly as Nav2 ($7.54$ vs.\ $3.37\,\text{s/m}$), matching the pattern observed in RQ1.1.

These differences across G1 and Go2 can be explained by the physical stability of each robot and the sensors each approach uses. The quadrupedal Go2 has four points of ground contact and a much lower center of mass than the bipedal G1, whose walking controller introduces continuous torso sway during turns and braking. This inherent postural stability allowed Nav2 to reduce its mean jerk more than four times ($3.30$ to $0.80\,\text{m/s}^3$) and reduce by half its heading oscillation from $1.04$ to $0.50\,\text{rad/m}$ on Go2, while Alpamayo remained jerky and oscillatory on both platforms (i.e., $3.69$ vs.\ $3.03\,\text{m/s}^3$ and $1.81$ vs.\ $1.53\,\text{rad/m}$). At the same time, zero-shot Alpamayo could not generalize on Go2's mechanical stability because its visual policy relies directly on egocentric RGB images. Whereas Alpamayo's indoor pretraining and NVIDIA's reference humanoid evaluations assume elevated, upright viewpoints (e.g., $0.88\,\text{m}$ in the benchmark and humanoid platforms such as the Unitree~G1~\cite{tian2026alpamayo,nvidia2026g1navigation}), the Go2 observes the scene from only $0.38\,\text{m}$ above the floor, altering the visual appearance of walls, furniture, and corridors. These results demonstrate that zero-shot Alpamayo adapts poorly to unseen robotic embodiments without retraining. Consistent with NVIDIA's own G1 fine-tuning results~\cite{nvidia2026g1navigation}, we hypothesize that embodiment-specific fine-tuning with demonstrations collected on the target platform would improve Alpamayo's performance, though this requires additional data collection and training per robot. In contrast, Nav2 scaled easily across the different robots, requiring only platform-specific footprint and controller parameters to achieve strong, consistent performance on both the G1 (70.0\% PASS) and the Go2 (83.3\% PASS). Therefore, this sub-question can be answered as follows:

\begin{custombox}{Answer to RQ1.2}
Nav2 outperformed Alpamayo on both robots, with its lead in collision-free completion increasing from 61.7\% on G1 to 78.3\% on Go2. Nav2 adapted easily to both platforms and showed safer, smoother navigation on the more stable Go2, whereas zero-shot Alpamayo performed worse on Go2, showing that it does not transfer well to new robots without fine-tuning.
\end{custombox}

\subsubsection{RQ1.3 -- Simulator Fidelity Effect}
\label{sec:rq13}

When evaluating both approaches across MuJoCo and IsaacSim, Nav2 maintained high goal-reaching reliability in both engines, arriving at the destination in 48 of the 60 test cases (80.0\%) in MuJoCo and 51 of the 60 cases (85.0\%) in IsaacSim, as shown in Table~\ref{tab:rq13}. Physical contact remained rare in both simulators, occurring in 4 runs (6.7\%) in MuJoCo and 3 runs (5.0\%) in IsaacSim, yielding collision-free completion rates of 73.3\% (44 cases) in MuJoCo and 80.0\% (48 cases) in IsaacSim. Across both platforms, Nav2 remained highly consistent: 52 of the 60 test cases produced the exact same pass or fail outcome in both engines, with 42 cases passing in both. Nav2 also achieved similar path efficiency in both simulators and completed routes faster in IsaacSim, averaging $79.8\,\text{s}$ compared with $84.6\,\text{s}$ in MuJoCo.

\begin{table}[ht]
\centering
\caption{Navigation performance by simulation engine across the 60 test cases per simulator (RQ1.3). PASS, ARR, and COLL report percentages with counts in parentheses; time and pace are averaged over
arriving executions. Bold values indicate the better result within each simulator pair, and arrows indicate whether higher ($\uparrow$) or lower ($\downarrow$) values are preferable.}
\label{tab:rq13}
\begingroup\footnotesize
\setlength{\tabcolsep}{1.25pt}
\renewcommand{\arraystretch}{1.13}
\begin{tabular*}{\linewidth}{@{\extracolsep{\fill}}llccccccccc@{}}
\toprule
\textbf{Approach} & \textbf{Simulator} & \textbf{PASS $\uparrow$} & \textbf{ARR $\uparrow$} & \textbf{COLL $\downarrow$} & \textbf{Falls $\downarrow$} & \textbf{SPL $\uparrow$} & \textbf{Err (m)
$\downarrow$} & \textbf{Time / Pace $\downarrow$} & \textbf{Jerk $\downarrow$} & \textbf{Osc.\ $\downarrow$} \\
 &  & \% ($n$) & \% ($n$) & \% ($n$) & $n$ (\%) & Mean & Mean / med. & s / s\,m$^{-1}$ & m/s$^3$ & rad/m \\
\midrule
Nav2 & MuJoCo & \textbf{73.3} (44) & \textbf{80.0} (48) & \textbf{6.7} (4) & \textbf{0} (0.0) & \textbf{0.73} & \textbf{4.27} / \textbf{0.16} & \textbf{84.6} / \textbf{3.89} & \textbf{1.92} &
\textbf{0.75} \\
Alpamayo & MuJoCo & 6.7 (4) & 13.3 (8) & 66.7 (40) & 2 (3.3) & 0.09 & 12.93 / 12.07 & 148.1 / 8.47 & 3.23 & 1.70 \\
\addlinespace[3pt]
Nav2 & IsaacSim & \textbf{80.0} (48) & \textbf{85.0} (51) & \textbf{5.0} (3) & \textbf{0} (0.0) & \textbf{0.79} & \textbf{3.30} / \textbf{0.19} & \textbf{79.8} / \textbf{3.45} & \textbf{2.18} &
\textbf{0.80} \\
Alpamayo & IsaacSim & 6.7 (4) & 11.7 (7) & 75.0 (45) & 3 (5.0) & 0.08 & 13.65 / 11.35 & 165.0 / 5.80 & 3.49 & 1.64 \\
\bottomrule
\end{tabular*}\par
\endgroup
\end{table}

Alpamayo obtained the exact same collision-free completion rate of 6.7\% in both simulators, passing 4 test cases in MuJoCo and 4 in IsaacSim, while showing slightly more collisions and falls in IsaacSim. Looking closer at individual test cases reveals that this identical overall rate hides low agreement between simulators. Across the seven unique test cases passed by Alpamayo, only one succeeded in both simulators, while three passed only in MuJoCo and three only in IsaacSim. In addition, collision verdicts disagreed in 19 of the 60 test cases for Alpamayo, compared with only 1 disagreement for Nav2.

These differences can be explained by how each approach interacts with simulator physics and rendering. For Nav2, navigation relies on geometric LiDAR scans and a fixed map, so the planned route and contact behavior change very little across simulators, with small differences in pass counts driven by physics-engine dynamics and sensor-based localization in long corridors. For Alpamayo, the behavior is much more sensitive because the model predicts waypoints directly from raw RGB images at every step. Small changes in lighting, reflections, shadows, or camera motion between MuJoCo and IsaacSim can alter an early waypoint prediction. In closed-loop navigation, those small early deviations quickly accumulate and send the robot down a completely different path, which explains why individual test cases flip between passing and failing across simulators. Moreover, the fact that photorealistic rendering in IsaacSim did not improve Alpamayo's 6.7\% completion rate indicates that its poor zero-shot performance is not merely caused by MuJoCo's simpler graphics, but rather by deeper issues such as viewpoint mismatch, which we investigate in RQ3.

For simulation-based testing of robotic systems, these results carry two practical takeaways. First, comparing only overall pass rates can be misleading, since two simulators may report the exact same aggregate score for a vision-based policy while disagreeing on almost every individual passing test case. Second, because both simulators still agreed on the overall ranking between Nav2 and Alpamayo and uncovered the same main failure modes, engineers can use fast, lightweight simulators like MuJoCo for frequent testing and reserve slower, higher-fidelity simulators like IsaacSim to validate tight-clearance and safety-critical scenarios where physical contact sensitivity matters most. Therefore, this sub-question can be answered as follows:

\begin{custombox}{Answer to RQ1.3}
Nav2 achieved 73.3\% collision-free completion in MuJoCo and 80.0\% in IsaacSim with low contact rates in both engines (6.7\% vs.\ 5.0\%), and 42 cases succeeded in both simulators (52 of 60 verdicts agreed). Alpamayo remained at 6.7\% in both engines, but only one test case succeeded in both, indicating low case-level consistency across simulators.
\end{custombox}

\subsubsection{Summary of RQ1}

Across RQ1.1--RQ1.3, Nav2 consistently outperformed zero-shot Alpamayo across all evaluated dimensions. Overall, Nav2 completed 76.7\% of the 120 test cases without collision (82.5\% arrivals), recorded no falls, stopped close to the goal with a median error of $0.18\,\text{m}$, and navigated nearly twice as fast and much more smoothly than Alpamayo. By contrast, zero-shot Alpamayo passed only 6.7\% of runs, collided in 70.8\% of executions (including 17 of 24 obstacle-free runs in \texttt{S0}), fell five times, and ended far from the destination with a median error of $11.91\,\text{m}$. The two approaches also behaved very differently when changing hardware and simulators. Relying on a 2D occupancy map and geometric LiDAR scans, Nav2 transferred easily from the humanoid G1 to the quadrupedal Go2, benefiting from Go2's stability to reach 83.3\% PASS with much smoother motion, and kept consistent verdicts across MuJoCo and IsaacSim (52 of 60 agreements). In contrast, since zero-shot Alpamayo maps RGB images directly to local waypoints, it degraded further on the low-camera Go2 and flipped verdicts on six of its seven passing cases across simulators, with photorealistic rendering in IsaacSim failing to improve its 6.7\% pass rate. Therefore, RQ1 can be answered as follows:

\begin{custombox}{Answer to RQ1}
Nav2 outperformed zero-shot Alpamayo across all tested robots and simulators in task completion, safety, accuracy, travel speed, and motion smoothness. In addition, Nav2 transferred reliably across both embodiments and simulation engines, whereas zero-shot Alpamayo degraded on the quadrupedal Go2 and showed low test-case consistency across simulators.
\end{custombox}

\subsection{RQ2 -- Effect of a Reactive Safety Shield}
\label{sec:rq2}

To examine whether a conventional safety layer can compensate for Alpamayo's high collision rate, we compared all 120 default-camera test cases with Nav2's reactive LiDAR collision monitor disabled and enabled. Contrary to expectation, enabling the shield did not improve safety, as shown in Table~\ref{tab:rq2}. Instead, the proportion of executions with collisions increased from 70.8\% without the shield to 75.8\% with it, corresponding to 85 and 91 runs, respectively. Looking at paired test cases reveals changes in both directions. 76 cases collided under both configurations, 9 collided only without the shield, and 15 collided only when the shield was enabled. Robot falls also increased from 5 to 9, with 2 falls occurring in both setups, 3 only in Alpamayo, and 7 only in Alpamayo + shield.

\begin{table}[ht]
\centering
\caption{Effect of enabling the reactive LiDAR safety shield on Alpamayo across the 120 default-camera test cases (RQ2). Stuck reports the mean percentage of episode time spent at low speed and the
corresponding mean duration in seconds. Contact reports mean contact duration across all executions, including contact-free runs. Bold values indicate the better result within the pair, and arrows
indicate whether higher ($\uparrow$) or lower ($\downarrow$) values are preferable.}
\label{tab:rq2}
\begingroup\footnotesize
\setlength{\tabcolsep}{1.25pt}
\renewcommand{\arraystretch}{1.13}
\begin{tabular*}{\linewidth}{@{\extracolsep{\fill}}llcccccccccc@{}}
\toprule
\textbf{Approach} & \textbf{Runs} & \textbf{PASS $\uparrow$} & \textbf{ARR $\uparrow$} & \textbf{COLL $\downarrow$} & \textbf{Falls $\downarrow$} & \textbf{SPL $\uparrow$} & \textbf{Err (m)
$\downarrow$} & \textbf{Stuck $\downarrow$} & \textbf{Contact $\downarrow$} & \textbf{Jerk $\downarrow$} & \textbf{Osc.\ $\downarrow$} \\
 &  & \% ($n$) & \% ($n$) & \% ($n$) & $n$ (\%) & Mean & Mean / med. & \% (s) & s & m/s$^3$ & rad/m \\
\midrule
Alpamayo & 120 & \textbf{6.7} (8) & \textbf{12.5} (15) & \textbf{70.8} (85) & \textbf{5} (4.2) & \textbf{0.08} & \textbf{13.29} / \textbf{11.91} & \textbf{20.3} (\textbf{43.0}) & \textbf{17.75} & 3.36 &
1.67 \\
Alpamayo + shield & 120 & 4.2 (5) & 7.5 (9) & 75.8 (91) & 9 (7.5) & 0.06 & 13.98 / 13.60 & 28.2 (63.7) & 24.10 & \textbf{3.28} & \textbf{1.46} \\
\bottomrule
\end{tabular*}\par
\endgroup
\end{table}

Even when a safety monitor cannot prevent every collision, it should at least reduce how long the robot stays in contact with obstacles. However, we observed the opposite effect. With the shield enabled, the mean contact time rose from $17.75\,\text{s}$ to $24.10\,\text{s}$, and the average time spent moving at low speed increased from $43.0\,\text{s}$ to $63.7\,\text{s}$. These two problems also tended to occur together in the same runs. Out of the 76 test cases that collided in both configurations, 47 showed both longer contact and more low-speed motion when the shield was active.
 
Task completion also decreased once the shield was enabled. Overall, collision-free passes fell from 8 to 5, goal arrivals dropped from 15 to 9, and the median final distance to the goal increased from $11.91\,\text{m}$ to $13.60\,\text{m}$. Looking at individual cases explains why this happened. The shield turned 2 previously colliding runs into clean passes, but 5 of Alpamayo's 8 original passes failed once the shield was active. Travel time showed a similar penalty. Although the average arrival time across all arriving runs appears shorter with the shield, only five test cases reached the goal under both configurations. On those five matched cases, the shield actually increased the mean travel time from $99.7\,\text{s}$ to $120.0\,\text{s}$. Finally, the small decreases in jerk and heading oscillation in Table~\ref{tab:rq2} do not mean smoother navigation, since they came from the robot spending much more time braking at low speed.

There are three main reasons why a reactive safety monitor that works well in Nav2 failed to protect Alpamayo. First, Nav2 combines its collision monitor with a local planner that actively finds a detour around obstacles. Alpamayo has no replanning layer and receives no feedback when the shield blocks its velocity commands. When the robot stops in front of an obstacle, its camera keeps capturing almost the same scene, so the model continues predicting waypoints into that obstacle, and the robot stays stuck near contact. Second, sudden braking does not cancel momentum immediately and can upset balance, especially on a bipedal humanoid, which matches the increase in falls from five to nine. Third, a 2D LiDAR scans only at one fixed height, so low or protruding obstacles can still cause contact. In addition, an early safety stop changes the robot's position and later camera views, which can push Alpamayo onto a different path that hits obstacles it previously avoided. Based on these findings, we hypothesize that protecting an end-to-end VLA requires more than a stop-only velocity filter. Effective safeguards likely need either a local recovery planner that steers the robot around obstacles or a mechanism that informs the policy when its commands are blocked. Telling temporary safety pauses apart from permanent deadlocks remains an open step that would require inspecting commanded versus executed velocities and progress toward the goal after each shield intervention. Therefore, this research question can be answered as follows:

\begin{custombox}{Answer to RQ2}
Adding the reactive LiDAR safety shield did not improve safety and further reduced task completion under the default cameras. Compared with Alpamayo, enabling the shield led to 6 more colliding runs, 4 more falls, longer contact and low-speed durations, and 3 fewer collision-free successes. The small reductions in jerk and heading oscillation coincided with prolonged braking rather than smoother navigation, suggesting that stop-only velocity filters without local replanning are insufficient to safeguard end-to-end VLAs.
\end{custombox}

\subsection{RQ3 -- Camera Configuration Sensitivity}
\label{sec:rq3}

To isolate how strongly zero-shot Alpamayo depends on camera geometry, we evaluated four head-mounted RGB camera configurations on the Unitree~G1 across all 60 G1 test cases. Specifically, we compared the baseline downward-tilted camera (\textit{Normal}) against a horizontal mount (\textit{Tilted up}), NVIDIA's physical RealSense D455 mount (\textit{D455}), and the camera geometry used in Alpamayo's indoor pretraining benchmark (\textit{Benchmark}). Since RQ2 showed that the reactive safety shield degrades performance, this study focuses on Alpamayo operating directly. As shown in Table~\ref{tab:rq3plain}, neither leveling the camera nor adopting the physical \textit{D455} mount improved overall task completion. Pointing the camera horizontally in \textit{Tilted up} resulted in slightly fewer colliding runs than \textit{Normal}, decreasing from 50 to 43. However, this did not lead to better navigation. On average, the robot spent more time in contact with obstacles, reaching $16.60\,\text{s}$ compared with $11.47\,\text{s}$ under \textit{Normal}, and completed fewer tasks, with passes falling from 5 to 4.

\begin{table}[ht]
\centering
\caption{Camera configuration sensitivity of zero-shot Alpamayo on the Unitree~G1 across the 60 G1 test cases. Each alternative mount is compared against the baseline \textbf{Normal} camera. Bold values indicate the best result in each column, and arrows indicate whether higher ($\uparrow$) or lower ($\downarrow$) values are preferable.}
\label{tab:rq3plain}
\begingroup\footnotesize
\setlength{\tabcolsep}{1.6pt}
\renewcommand{\arraystretch}{1.13}
\begin{tabular*}{\linewidth}{@{\extracolsep{\fill}}lcccccccccc@{}}
\toprule
\textbf{Camera} & \textbf{PASS $\uparrow$} & \textbf{ARR $\uparrow$} & \textbf{COLL $\downarrow$} & \textbf{Falls $\downarrow$} & \textbf{SPL $\uparrow$} & \textbf{Err (m) $\downarrow$} & \textbf{Stuck
$\downarrow$} & \textbf{Contact $\downarrow$} & \textbf{Jerk $\downarrow$} & \textbf{Osc.\ $\downarrow$} \\
 & \% ($n$) & \% ($n$) & \% ($n$) & $n$ (\%) & Mean & Mean / med. & \% & s & m/s$^3$ & rad/m \\
\midrule
\textbf{Normal} & 8.3 (5) & 18.3 (11) & 83.3 (50) & 3 (5.0) & 0.12 & 12.64 / 9.30 & 4.6 & 11.47 & 3.69 & 1.81 \\

Tilted up & 6.7 (4) & 15.0 (9) & 71.7 (43) & 3 (5.0) & 0.10 & 14.38 / 10.02 & 4.8 & 16.60 & 3.69 & 1.76 \\
D455 & 8.3 (5) & 11.7 (7) & 71.7 (43) & \textbf{0} (0.0) & 0.06 & 13.97 / 12.96 & \textbf{2.8} & \textbf{4.92} & 3.79 & 2.20 \\
Benchmark & \textbf{43.3} (26) & \textbf{56.7} (34) & \textbf{50.0} (30) & 1 (1.7) & \textbf{0.41} & \textbf{8.48} / \textbf{0.54} & 3.7 & 7.05 & \textbf{3.46} & \textbf{1.20} \\
\bottomrule
\end{tabular*}\par
\endgroup
\end{table}

The \textit{D455} mount showed a clear trade-off between local safety and task progress. It eliminated falls completely, cut mean contact time by more than half to $4.92\,\text{s}$, and matched the baseline count of five passes. At the same time, ARR fell from 11 to 7 and heading oscillation increased to $2.20\,\text{rad/m}$. Looking at individual test cases revealed that the two sets of five passes did not overlap at all. 4 of the 5 passes under \textit{Normal} happened on the \texttt{lounge} $\to$ \texttt{storage\_room} route, whereas 4 of the 5 passes under \textit{D455} happened on \texttt{toilets} $\to$ \texttt{rear\_entry}. Thus, the exact same 8.3\% pass rate hid opposite outcomes on 10 individual test cases. In contrast, switching to the \textit{Benchmark} camera produced large gains across almost every metric. Collision-free completion rose more than 5 times from 8.3\% to 43.3\%, increasing from 5 to 26 passing cases. Arrivals increased more than 3 times from 11 to 34, colliding runs dropped from 50 to 30, SPL rose from 0.12 to 0.41, and the median final distance to the goal fell from $9.30\,\text{m}$ to $0.54\,\text{m}$. Trajectories also became much steadier, with heading oscillation dropping from $1.81$ to $1.20\,\text{rad/m}$. At the case level, Alpamayo kept 4 of its 5 baseline passes and solved 22 new cases, 20 of which had collided under \textit{Normal}. Importantly, this jump happened equally in both simulation engines, with passing cases rising from 1 to 13 in MuJoCo and from 4 to 13 in IsaacSim. Even with this best camera setup, however, zero-shot Alpamayo is still outperformed by Nav2 on the same 60 G1 cases, where Nav2 achieved 70.0\% PASS and only 6.7\% collisions as shown in Table~\ref{tab:rq12}.

Overall, these results show that matching the full camera configuration has a much larger effect on zero-shot Alpamayo than adjusting the tilt angle alone. Because the \textit{Benchmark} setup changes height, pitch, field of view, and aspect ratio at the same time, these experiments show strong sensitivity to the overall camera configuration without isolating the individual contribution of each parameter. Therefore, this research question can be answered as follows:

\begin{custombox}{Answer to RQ3}
Zero-shot Alpamayo showed high sensitivity to the Unitree~G1 camera configuration. Neither \textit{Tilted up} nor the physical \textit{D455} mount improved task completion, whereas using the \textit{Benchmark} camera increased collision-free success from 8.3\% to 43.3\%, with equal gains in MuJoCo and IsaacSim. Even with this camera, however, Alpamayo still collided in half of the runs and showed a much lower success rate than Nav2 on G1 (70.0\%).
\end{custombox}

\subsection{RQ4 -- Arrival Oracle Sensitivity Study}
\label{sec:rq4}

Standard vision-and-language navigation benchmarks typically consider an episode successful when the robot stops within a wide $3.0\,\text{m}$ radius of the destination, and often report Oracle Success Rate to credit any run that passes near the goal~\cite{anderson2018evaluation,krantz2020beyond,nvidia2026alpamayo2edgerobotics}. Because indoor navigation requires stopping accurately near a landmark, our main evaluation used a much stricter $0.6\,\text{m}$ radius. To check whether this strict threshold unfairly penalized Alpamayo, we re-evaluated the 360 default-camera executions from RQ1 and RQ2 offline while increasing the arrival radius from $0.6\,\text{m}$ to $5.0\,\text{m}$. Keeping the recorded $10\,\text{Hz}$ trajectories, termination times, and contact histories unchanged, we computed three progressively less strict metrics at each radius. PASS requires finishing inside the radius without falling, colliding, or violating a map keep-out zone, ARR requires finishing inside without falling or aborting regardless of contact, and OSR credits any run whose trajectory entered the radius at least once.

\begin{table}[ht]
\centering
\caption{Sensitivity of PASS, ARR, and OSR rates (\%) to relaxing the arrival radius from $0.6\,\text{m}$ to $5.0\,\text{m}$ across the 360 default-camera executions (RQ4, 120 runs per approach). PASS requires finishing inside the region without falling, colliding, or violating a map keep-out zone; ARR requires finishing inside without falling or aborting; and OSR credits any recorded visit to the region.}
\label{tab:rq4}
\begingroup\footnotesize
\setlength{\tabcolsep}{1.25pt}
\renewcommand{\arraystretch}{1.13}
\begin{tabular*}{\linewidth}{@{\extracolsep{\fill}}lccccccc@{\hspace{7pt}}ccccccc@{\hspace{7pt}}ccccccc@{}}
\toprule
\textbf{Approach} & \multicolumn{7}{c}{\textbf{PASS (\%) $\uparrow$}} & \multicolumn{7}{c}{\textbf{ARR (\%) $\uparrow$}} & \multicolumn{7}{c}{\textbf{OSR (\%) $\uparrow$}} \\
\cmidrule(lr){2-8}\cmidrule(lr){9-15}\cmidrule(lr){16-22}
Radius (m) & 0.6 & 1.0 & 1.5 & 2.0 & 3.0 & 4.0 & 5.0 & 0.6 & 1.0 & 1.5 & 2.0 & 3.0 & 4.0 & 5.0 & 0.6 & 1.0 & 1.5 & 2.0 & 3.0 & 4.0 & 5.0 \\
\midrule
Nav2 & 76.7 & 77.5 & 77.5 & 77.5 & 77.5 & 77.5 & 77.5 & 82.5 & 83.3 & 83.3 & 83.3 & 83.3 & 83.3 & 83.3 & 85.0 & 85.0 & 85.0 & 85.0 & 85.0 & 85.8 & 85.8 \\
Alpamayo & 6.7 & 7.5 & 9.2 & 10.0 & 11.7 & 12.5 & 13.3 & 12.5 & 14.2 & 16.7 & 17.5 & 20.8 & 25.0 & 27.5 & 12.5 & 25.0 & 29.2 & 30.8 & 41.7 & 47.5 & 53.3 \\
Alpamayo + shield & 4.2 & 5.8 & 9.2 & 9.2 & 10.8 & 13.3 & 13.3 & 7.5 & 9.2 & 14.2 & 15.0 & 18.3 & 21.7 & 23.3 & 8.3 & 15.8 & 22.5 & 25.8 & 28.3 & 33.3 & 37.5 \\
\bottomrule
\end{tabular*}\par
\endgroup
\end{table}

\begin{figure}[ht]
\centering
\definecolor{f5nav}{RGB}{0,114,178}
\definecolor{f5pure}{RGB}{217,95,2}
\definecolor{f5shield}{RGB}{0,158,115}
\def\pw{3.95cm}
\def\ph{3.29cm}
%
{\footnotesize
\begin{tabular}{@{}c@{\hspace{1.8em}}c@{\hspace{1.8em}}c@{}}
\tikz[baseline=-0.5ex]{\draw[f5nav, line width=1.4pt] (0,0)--(16pt,0);\filldraw[draw=white,fill=f5nav,line width=0.4pt] (8pt,0) circle (2.0pt);}\; Nav2 &
\tikz[baseline=-0.5ex]{\draw[f5pure, line width=1.4pt] (0,0)--(16pt,0);\filldraw[draw=white,fill=f5pure,line width=0.4pt] (6.2pt,-1.8pt) rectangle (9.8pt,1.8pt);}\; Alpamayo &
\tikz[baseline=-0.5ex]{\draw[f5shield, line width=1.35pt, dash pattern=on 3.5pt off 1.8pt] (0,0)--(16pt,0);\filldraw[draw=white,fill=f5shield,line width=0.4pt]
(8pt,2.3pt)--(10.3pt,0)--(8pt,-2.3pt)--(5.7pt,0)--cycle;}\; Alpamayo + shield
\end{tabular}}\\[6pt]
%
\begin{subfigure}[b]{0.36\linewidth}
    \centering
    \begin{tikzpicture}[x=\pw, y=\ph]
        \node[anchor=south west, inner sep=0] at (0,0) {\includegraphics[width=\pw,height=\ph]{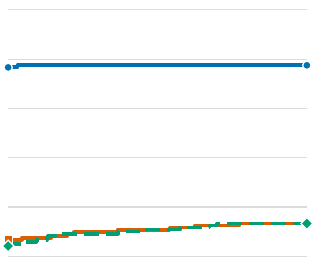}};
        \draw[line width=0.6pt] (0.0259,0.0235) -- (0.9741,0.0235);
        \draw[line width=0.6pt] (0.0259,0.0235) -- (0.0259,0.9624);
        \foreach \x/\lbl in {0.0259/0.6, 0.2198/1.5, 0.5431/3.0, 0.7586/4.0, 0.9741/5.0}
            \draw[line width=0.55pt] (\x,0.0235) -- ++(0,-3pt) node[below, font=\scriptsize, inner sep=2pt] {\lbl};
        \foreach \y/\lbl in {0.0235/0, 0.2113/20, 0.3991/40, 0.5869/60, 0.7746/80, 0.9624/100}
            \draw[line width=0.55pt] (0.0259,\y) -- ++(-3pt,0) node[left, font=\scriptsize, inner sep=2pt] {\lbl};
        \node[rotate=90, font=\footnotesize] at (-0.23, 0.493) {Executions (\%)};
        \node[font=\footnotesize] at (0.50, -0.17) {Arrival radius $R$ (m)};
        \node[right, font=\scriptsize, text=f5nav, inner sep=2pt] at (0.985, 0.7512) {77.5\%};
        \node[right, font=\scriptsize, text=f5pure, inner sep=2pt] at (0.985, 0.1859) {13.3\%};
        \node[right, font=\scriptsize, text=f5shield, inner sep=2pt] at (0.985, 0.1089) {13.3\%};
    \end{tikzpicture}
    \caption{Collision-Free Success (PASS).}
    \label{fig:response_pass}
\end{subfigure}\hfill
%
\begin{subfigure}[b]{0.30\linewidth}
    \centering
    \begin{tikzpicture}[x=\pw, y=\ph]
        \node[anchor=south west, inner sep=0] at (0,0) {\includegraphics[width=\pw,height=\ph]{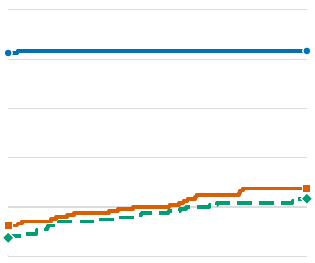}};
        \draw[line width=0.6pt] (0.0259,0.0235) -- (0.9741,0.0235);
        \foreach \x/\lbl in {0.0259/0.6, 0.2198/1.5, 0.5431/3.0, 0.7586/4.0, 0.9741/5.0}
            \draw[line width=0.55pt] (\x,0.0235) -- ++(0,-3pt) node[below, font=\scriptsize, inner sep=2pt] {\lbl};
        \node[font=\footnotesize] at (0.50, -0.17) {Arrival radius $R$ (m)};
        \node[right, font=\scriptsize, text=f5nav, inner sep=2pt] at (0.985, 0.8059) {83.3\%};
        \node[right, font=\scriptsize, text=f5pure, inner sep=2pt] at (0.985, 0.3070) {27.5\%};
        \node[right, font=\scriptsize, text=f5shield, inner sep=2pt] at (0.985, 0.2169) {23.3\%};
    \end{tikzpicture}
    \caption{Arrival Rate (ARR).}
    \label{fig:response_arr}
\end{subfigure}\hfill
%
\begin{subfigure}[b]{0.30\linewidth}
    \centering
    \begin{tikzpicture}[x=\pw, y=\ph]
        \node[anchor=south west, inner sep=0] at (0,0) {\includegraphics[width=\pw,height=\ph]{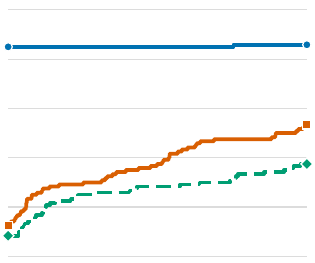}};
        \draw[line width=0.6pt] (0.0259,0.0235) -- (0.9741,0.0235);
        \foreach \x/\lbl in {0.0259/0.6, 0.2198/1.5, 0.5431/3.0, 0.7586/4.0, 0.9741/5.0}
            \draw[line width=0.55pt] (\x,0.0235) -- ++(0,-3pt) node[below, font=\scriptsize, inner sep=2pt] {\lbl};
        \node[font=\footnotesize] at (0.50, -0.17) {Arrival radius $R$ (m)};
        \node[right, font=\scriptsize, text=f5nav, inner sep=2pt] at (0.985, 0.8294) {85.8\%};
        \node[right, font=\scriptsize, text=f5pure, inner sep=2pt] at (0.985, 0.5242) {53.3\%};
        \node[right, font=\scriptsize, text=f5shield, inner sep=2pt] at (0.985, 0.3756) {37.5\%};
    \end{tikzpicture}
    \caption{Oracle Success Rate (OSR).}
    \label{fig:response_osr}
\end{subfigure}
\caption{Sensitivity of (a)~Collision-Free Success (PASS), (b)~Arrival Rate (ARR), and (c)~Oracle Success Rate (OSR) to relaxing the arrival radius $R$ from $0.6\,\text{m}$ to $5.0\,\text{m}$ across the
120 default-camera executions per approach. Each step marks an observed closest or final distance to the goal, and right-hand labels report the percentages at $5.0\,\text{m}$.}
\label{fig:response}
\end{figure}

As shown in Table~\ref{tab:rq4} and Figure~\ref{fig:response}, Nav2 was nearly unaffected by changes in the arrival radius.  Its performance remained almost flat across the entire range, moving only from 76.7\% to 77.5\% for PASS, from 82.5\% to 83.3\% for ARR, and from 85.0\% to 85.8\% for OSR. Specifically, the small gap between 85.0\% OSR and 82.5\% ARR at $0.6\,\text{m}$ came from two G1 runs that aborted their navigation action inside $0.6\,\text{m}$ ($0.44$--$0.45\,\text{m}$) and one contact-free G1 run that passed within $0.20\,\text{m}$ before stopping at $0.74\,\text{m}$ (converting to both ARR and PASS at $1.0\,\text{m}$), while one additional Go2 run aborted at $3.95\,\text{m}$ (raising OSR to 85.8\% at $4.0\,\text{m}$). This means that whenever Nav2 enters the $5.0\,\text{m}$ radius around the destination, its planner almost always guides the robot all the way to the target coordinates and stops within $0.6\,\text{m}$, whereas the remaining 14.2\% of runs fail earlier in the route and never come close to the goal. Both Alpamayo configurations showed a very different pattern, with a wide and growing gap between reaching the general area of the goal and completing the task safely. For Alpamayo, relaxing the radius from $0.6\,\text{m}$ to $3.0\,\text{m}$ caused OSR to increase from 12.5\% to 41.7\%, and further to 53.3\% at $5.0\,\text{m}$. However, ARR grew much more slowly, reaching only 20.8\% at $3.0\,\text{m}$ and 27.5\% at $5.0\,\text{m}$, while PASS rose modestly from 6.7\% to 11.7\% at $3.0\,\text{m}$ and 13.3\% at $5.0\,\text{m}$. Thus, Alpamayo's low success rate at $0.6\,\text{m}$ was not simply a matter of stopping slightly outside a tight boundary.

Alpamayo + shield followed the same overall trend. Its OSR increased from 8.3\% at $0.6\,\text{m}$ to 28.3\% at $3.0\,\text{m}$ and 37.5\% at $5.0\,\text{m}$, while ARR rose from 7.5\% to 23.3\%. In terms of collision-free completion, PASS climbed from 4.2\% at $0.6\,\text{m}$ to 13.3\% at $4.0\,\text{m}$ and then remained flat up to $5.0\,\text{m}$, since every additional visit and arrival above $4.0\,\text{m}$ involved physical contact. As shown in Figure~\ref{fig:response_pass}, the two Alpamayo curves stayed very close and crossed each other across the different radii, so which variant performed slightly better depended on the threshold. Regardless of the radius chosen, however, the main conclusion never changed, as Nav2 stayed more than 60 percentage points ahead of both Alpamayo variants even at $5.0\,\text{m}$.

Comparing the three panels of Figure~\ref{fig:response} at $5.0\,\text{m}$ also explains why getting near the destination rarely resulted in a clean pass for Alpamayo. Although Alpamayo reached the $5.0\,\text{m}$ region far more often than Alpamayo + shield (53.3\% vs.\ 37.5\% OSR), both ended up tied at 13.3\% PASS. Two separate failure modes account for this drop. First, many runs that entered the $5.0\,\text{m}$ zone did not stop inside it. For Alpamayo, nearly half of the runs that entered the $5.0\,\text{m}$ region subsequently moved back out of it and exhausted the $300\,\text{s}$ time limit, which explains why ARR (27.5\%) is roughly half of OSR (53.3\%). A similar, though smaller, drop from 37.5\% OSR to 23.3\% ARR occurred with Alpamayo + shield. Second, even when either Alpamayo variant did finish inside the $5.0\,\text{m}$ region, roughly half of those arrivals had already collided with walls or obstacles along the route, cutting ARR down to 13.3\% PASS in both cases. Consequently, Alpamayo's extra visits near the goal were absorbed by trajectories that either moved back away from the destination or had already suffered a collision, leaving no net gain in safe task completion.

\begin{figure}[ht]
    \centering
    \definecolor{f6dark}{RGB}{15,23,42}
    \definecolor{f6slate}{RGB}{71,85,105}
    \definecolor{f6gold}{RGB}{245,158,11}
    \definecolor{f6red}{RGB}{220,38,38}
    \definecolor{f6darkred}{RGB}{127,29,29}
    \definecolor{f6green}{RGB}{21,128,61}
    %
    {\footnotesize
    \begin{tabular}{@{}c@{\hspace{1.1em}}c@{\hspace{1.1em}}c@{\hspace{1.1em}}c@{\hspace{1.1em}}c@{}}
    \tikz[baseline=-0.6ex]\draw[line width=0.95pt,draw=f6dark,fill=white] (0,0) circle (2.6pt);\; Start &
    \tikz[baseline=-0.6ex]\draw[line width=0.5pt,draw=f6dark,fill=f6gold]
    (90:3.5pt)--(126:1.45pt)--(162:3.5pt)--(198:1.45pt)--(234:3.5pt)--(270:1.45pt)--(306:3.5pt)--(342:1.45pt)--(18:3.5pt)--(54:1.45pt)--cycle;\; Goal &
    \tikz[baseline=-0.6ex]\fill[f6dark] (0,0) circle (2.6pt);\; Final pose &
    \tikz[baseline=-0.6ex]\draw[line width=1.5pt,draw=f6red] (-2.3pt,-2.3pt)--(2.3pt,2.3pt) (-2.3pt,2.3pt)--(2.3pt,-2.3pt);\; First contact &
    \tikz[baseline=-0.6ex]\draw[line width=0.95pt,draw=f6slate,fill=white] (0,2.8pt)--(2.8pt,0)--(0,-2.8pt)--(-2.8pt,0)--cycle;\; Closest approach \\[3pt]
    \tikz[baseline=-0.6ex]\draw[line width=0.7pt,draw=f6darkred,fill=f6red,fill opacity=0.85] (-2.4pt,-2.4pt) rectangle (2.4pt,2.4pt);\; \texttt{S1} obstacle &
    \tikz[baseline=-0.6ex]\draw[line width=1.15pt,draw=f6green] (0,0)--(11pt,0);\; $0.6\,\text{m}$ radius &
    \tikz[baseline=-0.6ex]\draw[line width=1.05pt,draw=f6dark,densely dashed] (0,0)--(11pt,0);\; $3.0\,\text{m}$ radius &
    \tikz[baseline=-0.6ex]\draw[line width=1.0pt,draw=f6slate,dash pattern=on 2pt off 1.8pt] (0,0)--(11pt,0);\; $5.0\,\text{m}$ radius &
    \end{tabular}}\\[6pt]
    %
    \makebox[0.035\linewidth]{}\hfill
    \makebox[0.31\linewidth]{\small\textbf{Nav2}}\hfill
    \makebox[0.31\linewidth]{\small\textbf{Alpamayo}}\hfill
    \makebox[0.31\linewidth]{\small\textbf{Alpamayo + shield}}\\[3pt]
    %
    \raisebox{0.11\linewidth}{\rotatebox{90}{\footnotesize\textbf{\texttt{S0} (Clean)}}}\hfill
    \begin{subfigure}[t]{0.31\linewidth}
        \centering
        \includegraphics[width=\linewidth]{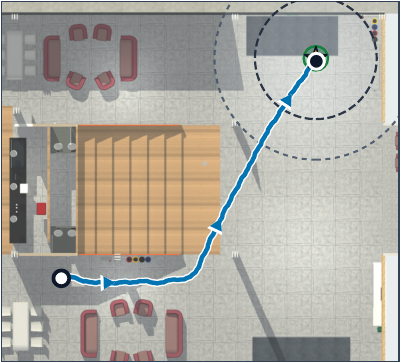}
        \caption{End $0.15\,\text{m}$ (PASS).}
        \label{fig:traj_nav2_s0}
    \end{subfigure}\hfill
    \begin{subfigure}[t]{0.31\linewidth}
        \centering
        \includegraphics[width=\linewidth]{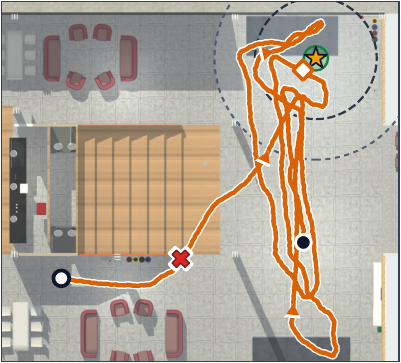}
        \caption{Min $0.86\,\text{m}$, end $9.10\,\text{m}$ (contact at $18\,\text{s}$).}
        \label{fig:traj_alpamayo_s0}
    \end{subfigure}\hfill
    \begin{subfigure}[t]{0.31\linewidth}
        \centering
        \includegraphics[width=\linewidth]{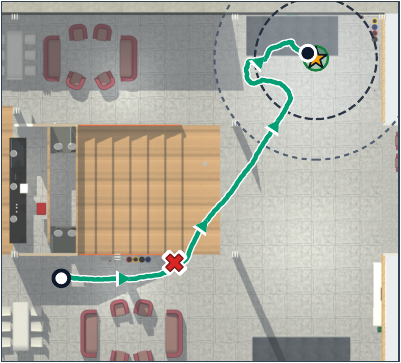}
        \caption{End $0.47\,\text{m}$ (contact at $19\,\text{s}$).}
        \label{fig:traj_shield_s0}
    \end{subfigure}

    \vspace{0.6em}

    \raisebox{0.065\linewidth}{\rotatebox{90}{\footnotesize\textbf{\texttt{S1} (Rotated seat)}}}\hfill
    \begin{subfigure}[t]{0.31\linewidth}
        \centering
        \includegraphics[width=\linewidth]{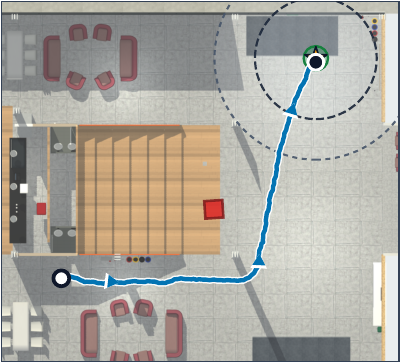}
        \caption{End $0.19\,\text{m}$ (PASS).}
        \label{fig:traj_nav2_s1}
    \end{subfigure}\hfill
    \begin{subfigure}[t]{0.31\linewidth}
        \centering
        \includegraphics[width=\linewidth]{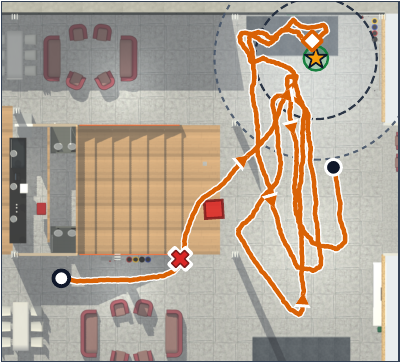}
        \caption{Min $0.87\,\text{m}$, end $5.45\,\text{m}$ (contact at $18\,\text{s}$).}
        \label{fig:traj_alpamayo_s1}
    \end{subfigure}\hfill
    \begin{subfigure}[t]{0.31\linewidth}
        \centering
        \includegraphics[width=\linewidth]{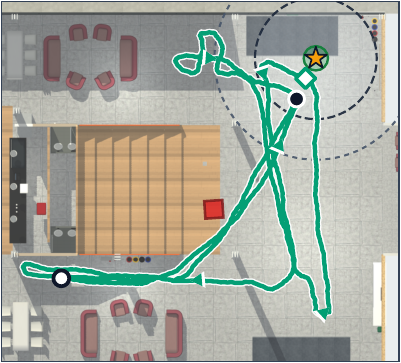}
        \caption{Min $1.12\,\text{m}$, end $2.22\,\text{m}$ (no contact, timeout).}
        \label{fig:traj_shield_s1}
    \end{subfigure}
    \caption{Top-down trajectories on the \texttt{toilets} $\to$ \texttt{rear\_entry} route in ``uni\_hall'' for the Unitree~G1 in IsaacSim under \texttt{S0} (clean, top row) and \texttt{S1} (rotated seat shown in red, bottom row). Concentric circles around the goal denote the $0.6\,\text{m}$, $3.0\,\text{m}$, and $5.0\,\text{m}$ arrival radii; black dots mark the final recorded pose, white diamonds mark the closest approach when the robot subsequently drifted away, and red crosses mark the first physical contact.}
    \label{fig:examples}
\end{figure}

Figure~\ref{fig:examples} illustrates these failure modes on the \texttt{toilets} $\to$ \texttt{rear\_entry} route in ``uni\_hall''. In \texttt{S0}, Nav2 followed a direct collision-free path and stopped $0.15\,\text{m}$ from the destination, as Figure~\ref{fig:traj_nav2_s0} depicts. Alpamayo approached within $0.86\,\text{m}$ of the goal, but then wandered back across the hall and ended $9.10\,\text{m}$ away, as Figure~\ref{fig:traj_alpamayo_s0} depicts, whereas Alpamayo + shield reached the goal and stopped at $0.47\,\text{m}$, as Figure~\ref{fig:traj_shield_s0} depicts. Crucially, both Alpamayo trajectories had already clipped the corner of the wooden bleachers at $18$--$19\,\text{s}$, long before entering the $5.0\,\text{m}$ radius. Stopping immediately upon reaching the goal area would therefore not have turned either execution into a safe pass. In \texttt{S1}, Alpamayo + shield avoided the added seat without any contact, came within $1.12\,\text{m}$ of the goal, and ended $2.22\,\text{m}$ away when the $300\,\text{s}$ time limit expired, as Figure~\ref{fig:traj_shield_s1} presents. 

These examples also highlight two subtle effects of relaxing the arrival oracle. First, a wider radius can credit episodes that never actually stopped. For example, at $5.0\,\text{m}$, 2 of Alpamayo's passing runs and 3 of Alpamayo + shield's passing runs were episodes that timed out inside the goal region rather than terminating intentionally. Second, as Table~\ref{tab:rq4} shows at the original $0.6\,\text{m}$ radius, OSR and ARR were identical for Alpamayo (12.5\% vs.\ 12.5\%) and nearly identical for Alpamayo + shield (8.3\% vs.\ 7.5\%). This confirms that the wide gap between OSR and ARR with a larger radius did not happen because Alpamayo failed to stop after reaching the $0.6\,\text{m}$ target, but rather because it passed through the wider goal area and then moved back outside it before the episode ended. Therefore, this research question can be answered as follows:

\begin{custombox}{Answer to RQ4}
The comparative conclusions do not change when relaxing the arrival tolerance from $0.6\,\text{m}$ to the $3.0\,\text{m}$ VLN threshold or even $5.0\,\text{m}$. Nav2 remained near 77.5\% PASS (76.7\% at $0.6\,\text{m}$), while Alpamayo and Alpamayo + shield reached only 13.3\% at $5.0\,\text{m}$, because most runs that approached the goal had already collided earlier or moved away instead of stopping inside the goal region.
\end{custombox}

\section{Discussion and Lessons Learned}
\label{sec:discussion}

Our evaluation revealed a wide gap between how zero-shot VLA navigation models perform on curated benchmarks and how they behave when integrated into realistic indoor robots. Below, we present five practical lessons from our experience for researchers and engineers building or testing VLA-based robotic navigation systems.

\textbf{Lesson 1 -- Modular navigation remains far safer, faster, and cheaper to run than zero-shot VLAs in mapped indoor spaces.}
Across all four research questions, zero-shot Alpamayo was not ready to replace a classical modular navigation stack. Even though our Nav2 baseline was assembled from standard ROS~2 components by an undergraduate student, it achieved 76.7\% collision-free completion with zero falls and navigated nearly twice as fast and much more smoothly than Alpamayo. Zero-shot Alpamayo passed only 6.7\% of the same tasks and collided in 70.8\% of executions, including 70.8\% of obstacle-free baseline runs. Even under its best camera setup in RQ3 or a $5.0\,\text{m}$ arrival radius in RQ4, it still collided in half of all runs with the \textit{Benchmark} camera and remained far behind Nav2. Beyond task performance, the two approaches impose very different computational demands. Nav2 runs lightweight geometric planning and control loops on CPU at $10$--$20\,\text{Hz}$, making onboard deployment straightforward with predictable reaction times. Alpamayo, by contrast, runs a 2.6-billion-parameter backbone and ten flow-matching steps at every decision, requiring a dedicated GPU. Even on high-end GPUs, inference latency delays responses to newly observed obstacles, which likely contributes to late detours, jerky motion, and collisions in tight corridors. For indoor domains where a building can be mapped once and destinations are known, such as campuses, hospitals, offices, or warehouses, practitioners should continue separating intent parsing from classical geometric planning, reserving mapless VLAs for unmapped or open-ended visual tasks once safer adaptation methods improve.

\textbf{Lesson 2 -- Zero-shot VLAs adapt poorly across robots and camera mounts, making target-specific fine-tuning essential.} 
Our results show that zero-shot Alpamayo is highly fragile whenever the deployment setup differs from its pretraining conditions. Nav2 transferred cleanly from the bipedal Unitree~G1 to the quadrupedal Unitree~Go2 by tuning only footprint and controller parameters, benefiting from Go2's stability to reach 83.3\% PASS with over four times lower jerk. Zero-shot Alpamayo degraded on Go2, falling to 5.0\% PASS and 6.7\% ARR because the robot's low $0.38\,\text{m}$ camera viewpoint differs from higher upright perspectives seen during training. Even on the exact same G1 robot in RQ3, changing only the head camera shifted collision-free completion from 8.3\% under \textit{Normal} and \textit{D455} up to 43.3\% under \textit{Benchmark}. Each mount exposed a distinct visual trade-off. For instance, leveling the camera in \textit{Tilted up} improved long-range corridor visibility but created a floor blind spot directly in front of the robot's feet, increasing contact duration. Pointing steeply downward at $-24.5^\circ$ in \textit{D455} gave a clear view of nearby floor obstacles, eliminating falls and cutting mean contact time to $4.92\,\text{s}$, but cut off distant corridor landmarks needed for longer routes. We hypothesize that \textit{Benchmark} succeeded much more often because its wide $120^\circ$ square field of view at $0.88\,\text{m}$ height simultaneously sees nearby obstacles and distant landmarks while matching Alpamayo's pretraining distribution. Consistent with NVIDIA's own Unitree~G1 fine-tuning report~\cite{nvidia2026g1navigation}, where fine-tuning tripled collision-free success on the D455 mount from 11.94\% to 40.08\%, we hypothesize that deploying Alpamayo reliably on real hardware requires highly specific fine-tuning tailored to the target robot, exact camera mount, locomotion controller, and environment. Practitioners should therefore avoid treating pretrained navigation VLAs as plug-and-play components and should budget for robot-specific data collection and retraining whenever changing embodiments or camera placements.

\textbf{Lesson 3 -- Passive safety shields can degrade VLA navigation when they lack replanning or recovery.}
A natural engineering instinct is to wrap a learned navigation policy with an existing LiDAR collision monitor as a safety net. In our RQ2 evaluation, this approach didn't work. Enabling Nav2's exact collision monitor on top of Alpamayo increased collisions from 70.8\% to 75.8\%, raised falls from 5 to 9, lengthened contact and low-speed durations, and reduced clean passes from 8 to 5. This happens because Nav2 pairs its collision monitor with a local costmap and planner that immediately compute a detour, whereas Alpamayo has no replanner and receives no feedback when its velocity commands are blocked. While the robot is close to an obstacle, the camera keeps feeding nearly identical frames to the model, causing Alpamayo to keep predicting waypoints into the obstruction while abrupt stops can destabilize bipedal balance, increasing the collision time. We conjecture that safeguarding end-to-end VLAs requires active recovery rather than stop-only filtering, such as handing control to a local geometric obstacle-avoidance planner during safety triggers or training shield-aware policies that learn to steer away when commands are suppressed. Engineers testing hybrid safety layers should explicitly monitor post-intervention progress and deadlocks rather than assuming a collision monitor will improve safety automatically.

\textbf{Lesson 4 -- Relaxed benchmark oracles can hide serious safety failures in physical robotics.}
Standard vision-and-language navigation benchmarks often evaluate policies with $3.0\,\text{m}$ goal tolerances and report Oracle Success Rate~\cite{krantz2020beyond,anderson2018evaluation}. As RQ4 showed, using those metrics alone would show an overly optimistic picture of Alpamayo. At $3.0\,\text{m}$ and $5.0\,\text{m}$, Alpamayo's OSR rose to 41.7\% and 53.3\%, yet its collision-free PASS rate reached only 11.7\% and 13.3\%. Inspecting individual trajectories revealed that most visits near the goal did not represent safe navigation, because the robot had already collided earlier along the route or kept moving back out of the goal area until timing out. In physical robotics, researchers and testing teams should always report collision-free completion alongside goal arrival and oracle proximity, and should verify that passing episodes actually stopped intentionally rather than expiring inside a loose threshold.

\textbf{Lesson 5 -- Multi-fidelity simulation exposes different risks, and camera alignment matters more than photorealism.}
A common assumption when testing vision-based policies is that higher rendering realism will narrow the sim-to-real gap and improve navigation. In our experiments, moving from MuJoCo's lightweight OpenGL rendering to ray-traced lighting in IsaacSim did not improve zero-shot Alpamayo's 6.7\% completion rate, whereas aligning the G1 camera geometry in RQ3 lifted passes equally to 43.3\% in both MuJoCo and IsaacSim. At the same time, comparing individual test cases in RQ1.3 showed that identical overall pass rates across simulators can hide severe test-verdict disagreement for vision-based policies, as only one of Alpamayo's passing cases succeeded in both engines. Meanwhile, IsaacSim uncovered more tight-clearance physical contacts for Alpamayo (45 vs.\ 40), whereas Nav2 kept similarly low contact counts in both engines (3 vs.\ 4). For simulation-based testing, teams should therefore avoid judging cross-simulator consistency from aggregate pass rates alone. Instead, our experience supports a practical multi-fidelity workflow where fast simulators like MuJoCo are used for frequent regression testing and sensor-mount checks, and heavier physics engines like IsaacSim are reserved to expose tight physical contacts before conducting costly hardware trials.

\section{Threats to Validity}

We considered potential threats to the validity of our study and adopted several measures to mitigate their impact.

A threat to \textbf{\textit{internal validity}} arises from confounding factors and execution variability across simulations, since robotic platforms, simulators, and camera mounts can differ in more than one parameter at a time, and closed-loop VLA inference relies on stochastic sampling. To mitigate these threats, all three navigation stacks shared the exact same ROS~2 Humble front-end, locomotion controllers, maps, obstacle layouts, and deterministic test cases, ensuring fair paired comparisons. In addition, we decoupled camera geometry from robotic embodiment in RQ3 by keeping the Unitree~G1 platform fixed while evaluating four camera configurations on the exact same 60 test cases. To control execution variability and avoid artificial timing stalls, we used fixed random seeds for obstacle generation and Alpamayo's waypoint sampler, and ran every simulation inside isolated Docker containers with dedicated GPU allocation so that inference servers and simulators never competed for hardware resources.

A threat to \textbf{\textit{construct validity}} concerns how we measured navigation effectiveness and safety. Relying on a single strict stopping radius ($0.60\,\text{m}$) or binary pass/fail verdicts could unfairly penalize a vision-language policy that does not receive exact metric goal coordinates, while binary collision checks alone do not capture contact duration or motion quality. To mitigate this risk, we evaluated every execution across multiple complementary metrics, including collision-free success, goal arrival regardless of contact, oracle proximity, collision rate and duration, physical falls, SPL, distance-normalized travel pace, and motion smoothness. Furthermore, we explicitly tested the sensitivity of our conclusions to the test oracle in RQ4 by evaluating the arrival radius from $0.60\,\text{m}$ to $5.0\,\text{m}$, confirming that the comparative ranking remained unchanged. Finally, both approaches used the same deterministic goal-resolution interface so that our evaluation isolated navigation execution from natural-language parsing differences.

A threat to \textbf{\textit{external validity}} concerns the generalizability of our findings beyond the evaluated simulated environments, robotic platforms, and zero-shot Alpamayo checkpoint. Since real-world deployments introduce sensor noise, dynamic pedestrians, and hardware wear, and since fine-tuned VLAs or unmapped buildings may behave differently, absolute performance figures may vary outside our experimental setup. To strengthen external validity, we reconstructed two structurally contrasting real-world campus environments from LiDAR surveys (a long, narrow corridor with lateral clutter and a wide glass-walled atrium), designed six stratified routes spanning $6.9\,\text{m}$ to $48.4\,\text{m}$ across five progressive unmapped obstacle scenarios, and evaluated two distinct legged embodiments, a bipedal humanoid and a quadruped, in two independent simulation engines with different physics and rendering pipelines, MuJoCo and NVIDIA IsaacSim. Extending this evaluation to physical robots and fine-tuned VLA policies remains important future work.

Finally, a threat to \textbf{\textit{conclusion validity}} relates to dependencies across test cases derived from the same six routes and to unequal subsets of arriving executions when comparing travel times. In particular, averaging raw arrival times over different sets of completed routes can make an approach that only completes short routes appear faster than one that solves long routes as well. To mitigate this threat, we complemented raw arrival times with distance-normalized travel pace ($\text{s/m}$) and strictly matched-case comparisons over identical test cases completed by both approaches. In addition, we supported all aggregate metrics with case-level paired analyses across RQ1--RQ4, verifying that our main conclusions hold consistently across embodiments, simulators, camera configurations, and arrival tolerances.

\section{Related Work}

\subsection{Modular and Vision-Language Navigation for Indoor Robots}

Classical indoor robot navigation relies on modular architectures that separate destination selection, mapping, global path planning, and local motion control. In ROS~2, Nav2~\cite{macenski2020marathon2} represents the standard open-source stack for this paradigm, combining occupancy-grid costmaps with geometric planners and local trajectory controllers. When a floor plan can be built once, and destinations are known, separating where the robot should go from how it should move yields predictable, transparent, and computationally lightweight navigation across both wheeled and legged platforms.

In contrast, Vision-and-Language Navigation (VLN) aims to guide robots directly from egocentric visual inputs and natural-language instructions without requiring a prebuilt metric map~\cite{anderson2018vision}. While early VLN work focused on discrete navigation graphs, continuous-environment benchmarks such as VLN-CE~\cite{krantz2020beyond} and simulators like Habitat~\cite{savva2019habitat} brought evaluation closer to physical motion using metrics such as Success Rate, SPL, and Oracle Success Rate~\cite{anderson2018evaluation}. Building on multimodal foundation models, recent navigation policies have moved toward generalist visual-action and Vision-Language-Action (VLA) architectures. NoMaD~\cite{sridhar2025nomad} uses goal-masked diffusion policies for unified visual navigation and exploration, whereas NaVILA~\cite{cheng2025navila} pairs a vision-language-action model with low-level locomotion policies for legged robots. Most recently, NVIDIA introduced Alpamayo~2 Edge for Robotics~\cite{tian2026alpamayo,nvidia2026alpamayo2edgerobotics}, a 2.6-billion-parameter VLA model that predicts local waypoints from RGB image histories and text instructions and reported strong route-following and object-goal results, along with substantial gains in collision-free success after embodiment-specific fine-tuning on a simulated Unitree~G1~\cite{nvidia2026g1navigation}.

Direct comparisons between modular stacks and end-to-end visual policies remain limited. Gervet et al.~\cite{gervet2023navigating} compared both paradigms in object-goal navigation across six unfamiliar homes and showed that a modular pipeline consistently outperformed an end-to-end policy in real-world execution. However, that study predated recent foundation VLA navigation models and did not investigate legged embodiments, head-camera placement, or cross-simulator behavior. Our study extends this by providing an independent comparison between a simple ROS~2 Nav2 baseline and zero-shot Alpamayo on the same indoor navigation tasks, evaluating both task completion and physical safety across two legged platforms and two simulation engines.

\subsection{Runtime Safety Monitoring and Shielding for Learned Controllers}

Since end-to-end neural navigation policies provide no collision-avoidance guarantees, runtime safety layers have been widely studied to monitor and override unsafe actions before they reach the robot. In reinforcement learning, Alshiekh et al.~\cite{alshiekh2018safe} formalized this idea through runtime shielding, blocking unsafe actions during both training and execution. In robotic control, safety filters based on control barrier functions~\cite{ames2019control} and reachability analysis generalize this principle to continuous physical dynamics by intervening whenever a learned command approaches an unsafe state~\cite{hsu2024safety}. Although effective, these frameworks typically assume an explicit dynamics model, a safe fallback controller, or shield-aware training so that the policy learns to adapt to safety interventions. In practical ROS~2 deployments, modular stacks such as Nav2 instead rely on a lightweight reactive LiDAR collision monitor~\cite{macenski2020marathon2,nav2collisionmonitor} that slows or stops the robot when obstacles enter predefined safety zones, while the surrounding costmaps and planner compute a detour around the obstruction.

When integrating a pretrained black-box VLA model, reusing this reactive collision monitor as a standalone safety layer is an appealing option because it avoids reintroducing maps or local path planning. Unlike formal shields or Nav2's integrated pipeline, however, this setup only suppresses velocity commands without computing a recovery path or informing the VLA that its motion was blocked. Our study directly evaluates this hybrid configuration by routing Alpamayo's velocity commands through Nav2's collision monitor. Our results show that, without replanning or policy feedback, adding a purely reactive safety filter degrades both safety and task completion, increasing collisions, falls, contact duration, and low-speed stalling.

\subsection{Testing, Simulation Fidelity, and Oracles for VLA-Enabled Robots}

Alongside advances in VLA architectures, recent research has focused on systematically testing and evaluating VLA-enabled robots in simulation. Existing benchmarks such as LIBERO~\cite{liu2023libero}, RLBench~\cite{james2020rlbench}, RoboCasa~\cite{nasiriany2024robocasa}, VLABench~\cite{zhang2025vlabench}, and NEBULA~\cite{peng2025nebula} predominantly target robotic manipulation and rely on binary end-state success rates. Complementary robustness benchmarks and empirical studies, including VLATest~\cite{wang2025vlatest}, LADEV~\cite{wang2024ladev}, LIBERO-Plus~\cite{fei2026libero}, and multimodal perturbation evaluations~\cite{zhou2025exploring,fang2025intention,guo2025robustness}, further show that high aggregate benchmark scores often hide sharp performance drops under distribution shifts or sensor perturbations.

Recent software testing work has also questioned the adequacy of coarse end-state oracles~\cite{barr2014oracle} for robotic VLAs. Valle et al.~\cite{valle2025evaluating} demonstrated that VLA executions with identical binary task outcomes can differ substantially in execution quality and safety, motivating finer-grained evaluation metrics and oracles~\cite{valle2026mango}. Related efforts have proposed metamorphic testing~\cite{valle2026metamorphic}, failure-aware test generation in FATE-VLA~\cite{kanwal2026fate}, and vision-language-model-based oracles in VISOR~\cite{saurabh2026visor}. Meanwhile, studies on simulation-based robotics testing~\cite{afzal2020study,collins2021review,li2024simpler} have emphasized that differences in contact physics, sensor simulation, and visual rendering across simulators can alter observed failure modes and test verdicts.

In summary, prior work has largely studied VLA testing in tabletop manipulation under a single simulator, evaluated VLN policies with relaxed proximity tolerances, or analyzed safety shields coupled with replanners. In contrast, our study bridges these gaps in indoor robot navigation by (i) comparing a modular ROS 2 stack against a foundation VLA model under an identical closed-loop simulation harness across two embodiments and two simulators, (ii) evaluating an off-the-shelf reactive LiDAR safety shield without replanning, (iii) isolating head-camera configuration sensitivity on the Unitree G1, and (iv)~quantifying how relaxing the arrival oracle from strict collision-free robotic tolerances ($0.60\,\text{m}$) to VLN-style thresholds ($3.0\,\text{m}$--$5.0\,\text{m}$) affects comparative conclusions.

\section{Conclusion}
In this paper, we conducted an empirical evaluation comparing zero-shot NVIDIA Alpamayo2-Edge Robotics, a hybrid variant guarded by a reactive LiDAR safety shield, and a modular ROS~2 Nav2 stack on indoor robotic navigation tasks. To our knowledge, this empirical evaluation is the first external audit of the Alpamayo2-Edge Robotics model. Across 540 closed-loop simulations spanning two legged embodiments (Unitree~G1 and Unitree~Go2), two simulation engines (MuJoCo and NVIDIA IsaacSim), two reconstructed university environments, six routes, and five unmapped obstacle scenarios, the modular Nav2 baseline consistently outperformed zero-shot Alpamayo in task completion, collision safety, final accuracy, travel speed, and motion smoothness.

Our results lead to four main conclusions. First, under default cameras, Nav2 achieved 76.7\% collision-free completion with zero falls and generalized cleanly across both robots and simulators, whereas zero-shot Alpamayo succeeded in only 6.7\% of runs, degraded further on the quadrupedal Go2, and exhibited low test-case consistency between MuJoCo and IsaacSim. Second, wrapping Alpamayo with Nav2's reactive LiDAR collision monitor backfired, increasing collisions, falls, contact duration, and low-speed stalling because a stop-only safety filter lacks local replanning and policy feedback. Third, zero-shot Alpamayo was highly sensitive to head-camera geometry on the Unitree~G1; matching its pretraining benchmark camera raised collision-free success from 8.3\% to 43.3\% across both simulators, yet still left a large gap with Nav2 (70.0\%) and a 50.0\% collision rate. Fourth, relaxing the arrival oracle from $0.60\,\text{m}$ to VLN-style thresholds ($3.0\,\text{m}$--$5.0\,\text{m}$) did not alter the comparative conclusions, since most near-goal visits by Alpamayo involved prior collisions or subsequent drift away from the target.

Overall, for indoor environments that can be mapped in advance, separating intent resolution from classical geometric planning remains substantially safer, faster, and more predictable than deploying a zero-shot VLA model. In future work, we plan to investigate embodiment- and camera-specific fine-tuning of Alpamayo using demonstrations collected in simulation, design active recovery mechanisms to safeguard learned policies without deadlocks, and validate our findings on physical Unitree~G1 and Go2 robots in dynamic spaces with moving pedestrians.

\section*{Replication Package}
To support transparency and reproducibility, we provide a complete replication package together with a companion project website.\footnote{Replication repository: \url{https://github.com/pablovalle/nav2-vs-alpamayo}} \footnote{Project website: \url{https://pablovalle.github.io/nav2-vs-alpamayo/}} The replication repository contains the experimental harness, the ROS~2 Humble configuration files for all three navigation configurations (Nav2, Alpamayo, and Alpamayo + Shield), the Docker setups for both MuJoCo and NVIDIA IsaacSim, the reconstructed ``uni\_mainfloor'' and ``uni\_hall'' environments, the 30 deterministic obstacle test cases (\texttt{S0}--\texttt{S4}) with their fixed random seeds, and the scripts needed to regenerate all tables and figures in this paper. It also includes the complete per-run metric logs and $10\,\text{Hz}$ ground-truth trajectories for all 540 closed-loop simulations (360 default-camera runs and 180 Unitree~G1 camera-configuration runs), allowing full offline re-evaluation without re-running the simulators. Re-executing the closed-loop VLA experiments additionally requires NVIDIA's publicly released Alpamayo~2 Edge for Robotics checkpoint.\footnote{\url{https://github.com/NVlabs/alpamayo2-edge-robotics}} Alongside the repository, the companion project website presents an accessible summary of the benchmark and hosts closed-loop simulation videos across both robots, both simulators, obstacle scenarios, and camera configurations, illustrating representative successes and failure modes.

\section*{Acknowledgments}
The authors are part of the Systems and Software Engineering group of Mondragon Unibertsitatea (IT1919-26), supported by the Department of Education, Universities and Research of the Basque Country. Pablo Valle is supported by the Pre-doctoral Program for the Formation of Non-Doctoral Research Staff of the Education Department of the Basque Government (Grant n. PRE\_2026\_2\_0274). Shaukat Ali is supported by the Co-tester project  (Project \#314544), funded by the Research Council of Norway.

\bibliographystyle{ieeetr}
\bibliography{bibliography}

\newpage

\appendix
\section*{Appendix}\label{sec:Appendix}

\section{Environment routes}\label{app:routes}

\begin{figure}[ht]
    \centering
    \begin{subfigure}[b]{\textwidth}
        \centering
        \includegraphics[width=\textwidth]{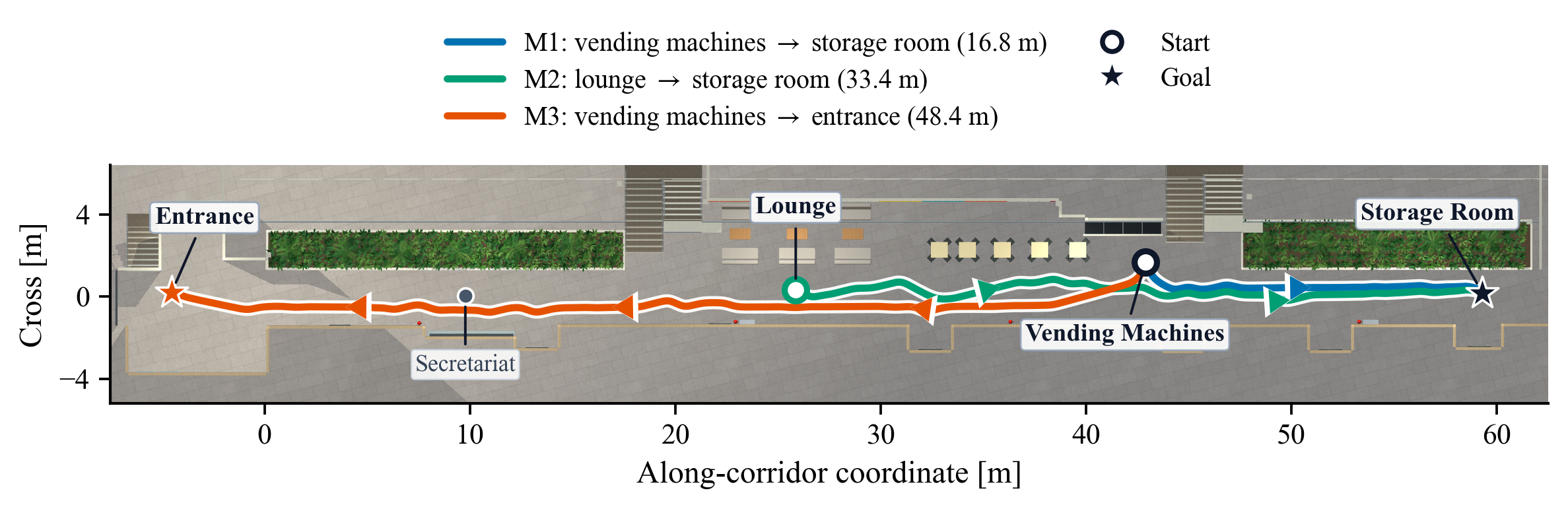}
        \caption{Stratified routes in ``uni\_mainfloor'' (rotated horizontally along the corridor axis).}
        \label{fig:routes_mainfloor}
    \end{subfigure}

    \vspace{0.6em}

    \begin{subfigure}[b]{0.72\textwidth}
        \centering
        \includegraphics[width=\textwidth]{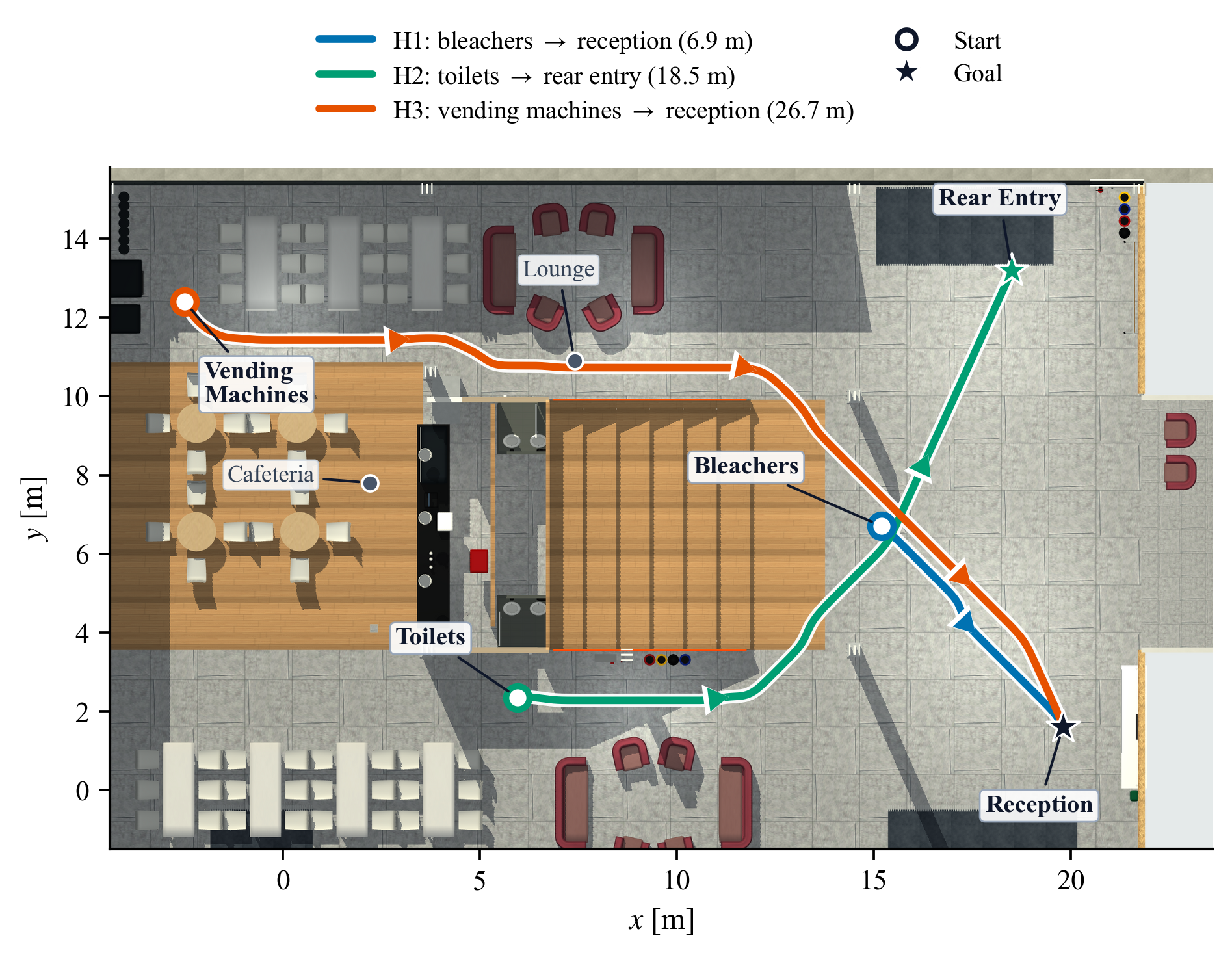}
        \caption{Stratified routes in ``uni\_hall''.}
        \label{fig:routes_hall}
    \end{subfigure}
    \caption{The six stratified evaluation routes overlaid on orthographic top-down architectural views of ``uni\_mainfloor''~(a) and ``uni\_hall''~(b). Each route is shown with its nominal obstacle-free path, direction of travel, start position (circle), and target destination (star).}
    \label{fig:routes}
\end{figure}

Figure~\ref{fig:routes} shows the six stratified evaluation routes selected from the 70 candidate origin--destination pairs across our two reconstructed university buildings. In each environment, we chose one short, one medium, and one long route based on their nominal obstacle-free A* path length on the prebuilt 2D occupancy map, ensuring that every navigation configuration is tested on both short local maneuvers and extended multi-turn traversals. All six routes are instantiated under the five obstacle scenarios (\texttt{S0}--\texttt{S4}) described in Table~\ref{tab:scenarios}, yielding 30 deterministic test cases in total.

In ``uni\_mainfloor'' (Figure~\ref{fig:routes_mainfloor}), all three routes follow the main institutional corridor bounded by walls, planters, recessed doorways, and lateral furniture. Route~\texttt{M1} (\texttt{vending\_machines} $\to$ \texttt{storage\_room}, $16.8\,\text{m}$) exits the vending-machine alcove and travels along the eastern corridor section past a long planter to the storage room. Route~\texttt{M2} (\texttt{lounge} $\to$ \texttt{storage\_room}, $33.4\,\text{m}$) starts at the central lounge, weaves past the seating tables and vending-machine alcove, and continues to the same eastern endpoint. Route~\texttt{M3} (\texttt{vending\_machines} $\to$ \texttt{entrance}, $48.4\,\text{m}$) traverses nearly the full corridor in the opposite direction, passing the lounge, staircase, secretariat, and western planter to reach the main entrance.

In ``uni\_hall'' (Figure~\ref{fig:routes_hall}), the routes span a wide multi-zone atrium with fewer guiding walls, requiring turns around central structures such as the wooden bleachers. Route~\texttt{H1} (\texttt{bleachers} $\to$ \texttt{reception}, $6.9\,\text{m}$) tests a short open-space crossing from the front of the bleachers directly to the reception counter. Route~\texttt{H2} (\texttt{toilets} $\to$ \texttt{rear\_entry}, $18.5\,\text{m}$) starts along the lower passage near the toilets, turns around the corner of the bleachers, and crosses the open hall diagonally to the rear entry. Finally, Route~\texttt{H3} (\texttt{vending\_machines} $\to$ \texttt{reception}, $26.7\,\text{m}$) begins near the cafeteria vending machines, follows the upper passage past the lounge sofas, rounds the upper edge of the bleachers, and continues diagonally to the reception counter.

\end{document}